%% file: main.tex
\documentclass{article}

\usepackage[T1]{fontenc}

\usepackage{microtype}
\usepackage{graphicx}
\usepackage{booktabs,multirow,makecell}
\usepackage{hyperref}

\usepackage[preprint]{icml2027}

\usepackage{amsmath,amssymb,mathtools,amsthm}
\usepackage{xcolor}
\usepackage{enumitem}
\usepackage[capitalize,noabbrev]{cleveref}
\usepackage{tikz}
\usetikzlibrary{arrows.meta,positioning,fit,backgrounds,calc}
\definecolor{calblue}{HTML}{2A78D6} %

\newcommand{\tbd}[1]{{\color{red}[TBD: #1]}}
\newcommand{\prelim}[1]{#1} %
\newcommand{\best}[1]{\textbf{#1}} %
\newcommand{\todo}[1]{{\color{orange}[TODO: #1]}}
\renewcommand{\tbd}[1]{\ignorespaces}
\renewcommand{\todo}[1]{\ignorespaces}

\newcommand{\method}{\textsc{CalKV}} %
\newcommand{\theauthors}{the authors}
\newcommand{\theauthorsposs}{the authors'}
\newcommand{\linksword}{Anonymized links}
\renewcommand{\theauthors}{the author}
\renewcommand{\theauthorsposs}{the author's}
\renewcommand{\linksword}{Links}
\newcommand{\coderepo}{Code, result files and the registered plans are available at \url{https://github.com/Kyouma45/calkv}.} %
\newcommand{\R}{\mathbb{R}}
\newcommand{\LSE}{\mathrm{LSE}}
\newcommand{\Xset}{\mathcal{X}}
\newcommand{\Eset}{\mathcal{E}}
\newcommand{\oX}{o_{\Xset}}
\newcommand{\oE}{o_{\Eset}}
\newcommand{\ofull}{o_{\text{full}}}
\newcommand{\hatoE}{\hat o_{\Eset}}
\newcommand{\kt}{\tilde k}
\newcommand{\vt}{\tilde v}
\newcommand{\qt}{\tilde q}

\theoremstyle{plain}
\newtheorem{proposition}{Proposition}

\theoremstyle{definition}

\icmltitlerunning{What Learned KV-Cache Compensation Actually Repairs}

\hypersetup{pdftitle={What Learned KV-Cache Compensation Actually Repairs},pdfauthor={Satyam Rai},pdfsubject={},pdfkeywords={KV cache compression, eviction, long context}}
\begin{document}

\twocolumn[
  \icmltitle{What Learned KV-Cache Compensation Actually Repairs}

  \begin{icmlauthorlist}
    \icmlauthor{Satyam Rai}{indep}
  \end{icmlauthorlist}

  \icmlaffiliation{indep}{Independent Researcher}
  \icmlcorrespondingauthor{Satyam Rai}{satyamrai@kyouma45.com}

  \icmlkeywords{KV cache compression, eviction, long context, efficient inference}

  \vskip 0.3in
]

\printAffiliationsAndNotice{}

\input{sections/abstract}
\input{sections/introduction}
\input{sections/related}
\input{sections/analysis}
\input{sections/method}
\input{sections/experiments}

\input{sections/limitations}
\input{sections/conclusion}

\input{sections/statements}

\bibliography{references}
\bibliographystyle{icml2027}

\newpage
\appendix
\onecolumn
\input{sections/appendix}

\end{document}

%% file: sections/abstract.tex
\begin{abstract}
Many methods that compress the key--value (KV) cache of a pretrained Transformer add a compact \emph{compensation} for the tokens they discard, such as their mean key and value; the learned ones we designed help only if all compressed layers are calibrated jointly against the full model's predictions.
Fitted layer by layer, they give no gain, training-free compensations help little, and joint calibration also improves a published compensation, LESS, by 0.34 nats over its own layer-by-layer fit.
We ask what this calibration repairs, using \method{}, which corrects the discarded tokens' mean key and value with two small networks.
Given another document's statistics, it keeps 82--92\% of its gain: the repair depends little on the discarded content, which explains why a recurrent state that stores 65 times more does no better, though the document's own statistics add a small, significant part (8--18\% of the gain on all three models).
Nor is it a fixed linear shift: in a direct measurement registered in advance, only 8\% of the reduction \method{} makes in the hidden-state error of \mbox{Qwen3-0.6B} is linearly predictable from the full model's hidden states.
The repair is cheap, leaves the model's weights untouched and applies broadly: on \mbox{Qwen3-8B}, without re-tuning, \method{} lowers the loss on tokens that depend on long context by 0.26 nats for RazorAttention at 25\% of the cache, a gain that replicates on a fresh held-out set registered in advance and reaches 0.32 nats at 32K tokens, adds 1.2--1.8 points on RULER for RazorAttention and CAKE and 2.3 for KVzip, the strongest selector we tested, and carries over to \mbox{Llama-3.1-8B} and \mbox{Llama-3.2-1B}.
\end{abstract}

%% file: sections/introduction.tex
\section{Introduction}
\label{sec:intro}

With long inputs, the key--value (KV) cache becomes the main memory cost of serving a Transformer.
\mbox{Qwen3-8B}~\citep{qwen3} stores 144\,KiB of keys and values per token, so a single 128K-token context needs about 18\,GiB: more than the model's weights, and every generated token must read all of it.
Many methods therefore shrink a pretrained model's cache without retraining.

Most of them keep some past tokens and discard the rest.
StreamingLLM keeps the first few tokens and a recent window~\citep{streamingllm}.
SnapKV and CAKE keep the tokens that the most recent queries attend to~\citep{snapkv,cake}.
RazorAttention keeps the full cache only in a few ``retrieval heads''~\citep{razorattention}.
Because discarded tokens can still matter, many methods also add a \emph{compensation} for them.
RazorAttention adds one token that holds the mean key and value of the discarded tokens, ResKV adds centroids~\citep{reskv}, MomentKV adds moment statistics~\citep{momentkv}, and other methods learn a memory of the discarded tokens on a frozen model~\citep{less,indexmem,residualmass}.
The gains are modest, and \citet{gatingevict} find that enlarging a learned memory of the discarded tokens barely helps.
This paper asks what a compensation actually has to repair.

\paragraph{Training-free statistics are wrong, and fitting their corrections layer by layer does not help.}
Exact attention is a weighted average of attention over the kept and the discarded tokens (\cref{prop:decomp}); on \mbox{Qwen3-0.6B}, the usual estimates of the discarded tokens' \emph{share} of the attention and of their output, their \emph{contribution}, are far off (\cref{sec:analysis}).
Learned corrections of these statistics, trained to reproduce each layer's attention output, look accurate layer by layer but give no gain for the model as a whole.
Trained jointly, with all compressed layers updated together to match the full model's next-token predictions, they work.

\paragraph{Joint calibration barely uses the discarded content.}
With controls registered in advance, we then ask what the jointly calibrated correction uses. Given another document's statistics, it keeps 92\% of its gain on \mbox{Qwen3-0.6B} and 82\% on \mbox{Qwen3-8B}; given fixed average statistics, 91\% and 84\%; and a LoRA adapter of the same size that sees no statistics at all matches it on both models.
The document's own statistics add a small but significant part (0.05--0.07 nats), about what \method{} adds on top of the adapter.
Nor, on \mbox{Qwen3-0.6B}, is the repair a fixed linear shift: a registered direct measurement finds its effect on the hidden states mostly not linearly predictable from the full model's.
This explains why a recurrent state that stores 65 times more does no better.

\paragraph{A cheap repair that applies broadly.}
\method{} corrects the discarded tokens' mean key and value with two small networks; per request it stores about one cached token per KV head, and at initialization it is exactly RazorAttention's compensation token.
Unlike an equal-size adapter, which matches its gain, it leaves the model's weights untouched (\cref{sec:exp-state}).
On \mbox{Qwen3-8B}, without re-tuning, it lowers RazorAttention's loss on tokens that depend on long context by 0.26 nats at 25\% of the cache, by the same amount on a fresh held-out set registered before it ran and by 0.32 nats at 32K tokens, and adds 1.2--1.8 points on RULER for RazorAttention and CAKE and 2.3 for KVzip, the strongest selector we tested, at 10\% of the cache; it also transfers to \mbox{Llama-3.1-8B} (\cref{sec:exp-scale}).
On \mbox{Qwen3-0.6B}, our development model, the gains are larger (\cref{sec:exp-main}).
All decision rules were fixed before the corresponding results existed, and failed tests are reported (\cref{app:record}).

\paragraph{Contributions.}
\begin{itemize}[leftmargin=*,itemsep=2pt,topsep=2pt]
  \item Evidence that our learned compensations work only when calibrated jointly: layer-by-layer fitting fails for two different compensations, and joint calibration makes both work, across seeds and out of domain, and also improves a published one, LESS (\cref{sec:analysis,sec:exp-joint}).
  \item Controls, registered in advance, showing that what joint calibration repairs depends little on the discarded content, which explains why larger memories do not help, though on \mbox{Qwen3-0.6B} it is not a fixed linear shift (\cref{sec:exp-mech}).
  \item \method{}, a cheap compensation that can be added to existing eviction methods, tested under pre-registered decision rules on three eviction methods and two model families, at budgets from 5\% to 50\% of the cache, at 8K to 32K tokens, and on RULER and LongBench (\cref{sec:method,sec:exp-main,sec:exp-shift,sec:exp-scale}).
\end{itemize}
\coderepo

%% file: sections/related.tex
\section{Related Work}
\label{sec:related}

\paragraph{Choosing what to keep.}
Eviction methods keep a few initial tokens and a recent window~\citep{streamingllm}, the tokens recent queries attend to~\citep{h2o,snapkv}, budgets spread across layers or heads~\citep{pyramidkv,adakv,dynamickv,cake,squeezeattention}, the full cache only in retrieval heads~\citep{retrievalhead,duoattention,razorattention,headkv}, or whole layers~\citep{lighttransfer,flux}; RDKV~\citep{rdkv} adds quantization.
Some learn the eviction decision itself, with gates or retaining heads trained against the full model or a teacher score~\citep{dms,locret,fastkvzip,lkv}.
\method{} does not choose what to keep and can be added to any of these methods.

\paragraph{Compensating for discarded tokens.}
Training-free methods merge discarded tokens into centroids~\citep{d2o,reskv}, reconstruct their values (VECTOR;~\citealp{vector}), refit the kept entries~\citep{attnmatching,kvsurgeon}, or patch the weights~\citep{patchkv}.
MomentKV~\citep{momentkv} stores the count, mean key, mean value and value--key covariance of the discarded tokens and corrects the mean value in closed form; \method{}'s correction is a learned counterpart.
Learned compensations on frozen models write discarded tokens into a memory or summary fitted layer by layer, to each layer's attention output~\citep{less,indexmem,core,kvsculpt} or attention logits~\citep{residualmass}.
End-to-end training against the full model has been used for gates and for compensation: \citet{gatingevict} train a gate over centroid compensation by KL to the full model's predictions, and find that a larger memory read outside the softmax barely helps; RestoreKV~\citep{restorekv} self-distills restore tokens that read the full cache once after prefill and write a compact, context-conditioned cache within the budget, with large gains on KVzip.
Our finding that the repair depends little on the discarded content concerns compensations from its statistics, not ones that read it.
Better local reconstruction can worsen the final output~\citep{localcounter}; we compare layer-wise and joint calibration head-to-head on the same compensations, and separate the discarded tokens' share of the attention from their contribution; DGE~\citep{dge} reports that restoring the share alone gives no gain on LongBench.
That layer-wise fitting falls short of end-to-end calibration is well known for weight quantization~\citep{brecq,omniquant,aqlm,pvtuning,guidedquant}; we show that it decides whether KV compensation works at all.

\paragraph{Questions unknown at compression time.}
Methods that score tokens with the current question degrade when the cache is reused for later questions~\citep{scbench}.
KVzip~\citep{kvzip} scores tokens without the question, by how well the context can be reconstructed, and Expected Attention~\citep{expectedattn} estimates the attention of future queries.
A matched-budget audit~\citep{queryvis} shows that method rankings change when the question is hidden at compression time.
\Cref{app:related} discusses further related work.

%% file: sections/analysis.tex
\section{Why Training-Free Compensation Fails}
\label{sec:analysis}

\subsection{Attention over a compressed cache}

Consider one attention head and a query $q$ at position $t$, with scores $s_j=q^\top k_j/\sqrt d$ for the past tokens $j\le t$.
An eviction method splits the past tokens into a kept set $\Xset$ and a discarded set $\Eset$.
For any set $\mathcal S$ of tokens, let $\LSE_{\mathcal S}=\log\sum_{j\in\mathcal S}e^{s_j}$ be the logarithm of its softmax normalizer, and $o_{\mathcal S}=\sum_{j\in\mathcal S}e^{s_j-\LSE_{\mathcal S}}v_j$ softmax attention restricted to $\mathcal S$.

\begin{proposition}[Kept--discarded merge identity]
\label{prop:decomp}
Full softmax attention satisfies
\begin{equation}
\begin{gathered}
\ofull=\lambda\,\oX+(1-\lambda)\,\oE,\\
\lambda=\sigma\!\left(\LSE_{\Xset}-\LSE_{\Eset}\right)=\frac{Z_\Xset}{Z_\Xset+Z_\Eset},
\end{gathered}
\label{eq:decomp}
\end{equation}
where $Z_{\mathcal S}=e^{\LSE_{\mathcal S}}$.
For any estimates $\hat\lambda$ and $\hatoE$, the output $o=\hat\lambda\oX+(1-\hat\lambda)\hatoE$ has error
\begin{equation}
o-\ofull=(\hat\lambda-\lambda)(\oX-\oE)+(1-\hat\lambda)(\hatoE-\oE).
\label{eq:err}
\end{equation}
\end{proposition}
This is the standard identity for merging partial softmax results, used for example in online softmax and FlashAttention~\citep{onlinesoftmax,flashattention}; we use it as a lens on compensation (proof in \cref{app:proofs}).
Here $\lambda$ is the share of the attention that falls on the kept tokens, and $1-\lambda$ the share that falls on the discarded ones.
Attention over the kept tokens gives $\oX$ and $\LSE_\Xset$ exactly.
To reproduce full attention exactly, a compensation would have to estimate two quantities for every query: the discarded tokens' log-normalizer $\LSE_\Eset$, which fixes their \emph{share}, and their attention output $\oE$, which we call their \emph{contribution}.
Plain eviction sets $\hat\lambda=1$ and incurs the error $(1-\lambda)(\oX-\oE)$.

\subsection{Training-free statistics are far off}
\label{sec:keep-or-summarize}

Plain eviction's error can be reduced by keeping more tokens or by summarizing the discarded ones in fixed memory.
Keeping $k$ more tokens reduces it roughly in proportion to $k/n_{\text{eff}}$, if the discarded attention is spread over about $n_{\text{eff}}$ tokens (the exponential of its entropy).
A fixed summary (a count, means and covariances) gives both the share and the contribution up to a second-order error, but only if the discarded scores differ little from their mean (\cref{prop:summary}, \cref{app:proofs}).
RazorAttention's compensation token~\citep{razorattention} uses the first-order estimates, the mean value $\bar v$ and $\log n+q^\top\bar k/\sqrt d$; MomentKV~\citep{momentkv} adds a covariance term to the contribution.

We measured the tokens that CAKE~\citep{cake} discards at 15\% of the cache on \mbox{Qwen3-0.6B} (validation books, 8K-token contexts).
Even after CAKE's selection, the error of the attention output is still \prelim{61\%} of its error with the recent window alone (median over heads).
The discarded attention is spread over a median of about \prelim{800} tokens per head, out of roughly 6,600 discarded tokens, so keeping a few more tokens would change little.
Yet it is far from even: the variance of the scores over the discarded set is \prelim{8.3} on average (median \prelim{6.2}), well outside the range where a fixed summary is accurate.
The first-order estimate $\log n+\bar s$ of the log-normalizer is too low by \prelim{3.1} nats on average (by Jensen's inequality it is always too low), and adding the exact second-order term overshoots, leaving an average error of \prelim{1.1} nats.
The mean value is also a poor estimate of the contribution: the discarded attention falls mostly on about an eighth of the discarded tokens, while the mean value weights all of them equally.
So neither keeping a few more tokens nor training-free statistics recovers much (\cref{sec:exp-main}).
A jointly calibrated correction of these statistics recovers far more, but, as we show in \cref{sec:exp-mech}, mostly not by fixing these estimates.

%% file: sections/method.tex
\section{Method}
\label{sec:method}

\method{} adds a learned compensation to an existing eviction method.
The pretrained model is not modified; only small compensation networks are trained.

\subsection{Correcting two simple statistics}
\label{sec:method-comp}

\paragraph{Statistics.}
An eviction method decides, for every KV head, which cached tokens to keep (under grouped-query attention, a KV head is a key--value cache shared by several query heads).
For each KV head we store three statistics of the discarded tokens, computed once when the prompt is compressed: their number $n_\Eset$, their mean key $\bar k_\Eset$ and their mean value $\bar v_\Eset$.
Together they take about the memory of one cached token.
RazorAttention stores the same statistics as a single ``compensation token'' with key $\bar k_\Eset$, value $\bar v_\Eset$ and a logit bias of $\log n_\Eset$.
Inside the softmax, this amounts to the first-order estimates of \cref{prop:summary}: $\LSE_\Eset\approx\log n_\Eset+q^\top\bar k_\Eset/\sqrt d$ and $\oE\approx\bar v_\Eset$.

\paragraph{Learned correction.}
\method{} keeps these statistics and learns to correct both estimates as a function of the query:
\begin{equation}
\begin{aligned}
\hat\zeta&=\log n_\Eset+\frac{q^\top\bar k_\Eset}{\sqrt d}+f\big(\log n_\Eset,\,q^\top\bar k_\Eset,\,\hat q\big),\\
\hatoE&=\bar v_\Eset+g\big([\hat q;\ \mathrm{RMS}(\bar v_\Eset);\ \mathrm{RMS}(\bar k_\Eset)]\big),
\end{aligned}
\label{eq:comp}
\end{equation}
and the head's output is
\begin{equation}
o=\hat\lambda\,\oX+(1-\hat\lambda)\,\hatoE,\qquad\hat\lambda=\sigma\big(\LSE_\Xset-\hat\zeta\big).
\end{equation}
Here $\hat q$ is the query before the rotary position encoding, scaled to unit length, and $\mathrm{RMS}(\cdot)$ rescales a vector to unit root-mean-square.
As in RazorAttention's token, $\bar k_\Eset$ averages the cached keys, which already carry the rotary encoding, and $q^\top\bar k_\Eset$ uses the rotated query.
The share correction $f$ is a two-layer network per query head (hidden width 32); the contribution correction $g$ is a two-layer network per KV head (hidden width 233), shared by the query heads that use that KV head.
Their output layers start at zero, so \method{} initially equals RazorAttention's compensation token.

\paragraph{The contribution can absorb errors in the share.}
By \cref{eq:err}, for any share estimate there is a contribution estimate that makes the output exact (\cref{eq:absorb}, \cref{app:proofs}), so a flexible enough estimate of the contribution can make up for a wrong share, but not the other way round: a corrected share paired with a poor contribution estimate only gives that estimate more weight.
\Cref{sec:exp-mech} shows that $g$ carries almost all of the gain, and that most of the gain does not depend on the statistics.

\paragraph{Cost.}
The statistics cost about one token per compressed KV head in bf16, as the budgets count them (our implementation stores them in fp32; \cref{app:speed}).
The networks $f$ and $g$ have 1.02M (\mbox{Qwen3-0.6B}) and 1.09M (\mbox{Qwen3-8B}) parameters per layer, 94\% and 88\% of them in $g$; this fixed cost does not grow with the context and is shared by all requests (\cref{app:memory}).

\subsection{Joint calibration}
\label{sec:method-train}

We train only the compensation networks; the model stays frozen.
The model is configured exactly as it will be used: the eviction method's choices are applied in every head, and every head uses its compensation.
All compensation networks are then trained together to minimize the KL divergence between the full model's next-token distribution and the compressed model's, on PG-19 training books.
Training uses Adam (learning rate $3\times10^{-4}$, cosine decay) on one 8K-token book per step with the loss at 512 sampled positions, runs for 200 steps, and is extended in blocks of 100 steps only while the validation loss improves by more than 1\% (\cref{app:impl}).
We call this \emph{joint calibration}.

The common alternative is to fit each layer's module to reproduce that layer's exact attention output, using inputs from the uncompressed model.
This is cheaper and looks accurate layer by layer.
In our experiments it gives no gain for the model as a whole, and fitting each layer on inputs from the already-compressed earlier layers helps little (\cref{sec:exp-joint}).
We calibrate each eviction method and budget separately; a calibration carries over to longer inputs and to larger budgets (\cref{sec:exp-scale}, \cref{app:record}).
On \mbox{Qwen3-8B}, 200 steps took 35 minutes on one GPU (\cref{sec:exp-scale}).

\subsection{A larger alternative: a recurrent state}
\label{sec:method-bank}

To test whether more memory helps, we also replace the contribution correction $g$ by a recurrent state that reads every discarded token rather than their mean.
The state is a $128\times128$ matrix per KV head, written from the cached keys and values of the discarded tokens with the Gated DeltaNet-2 update rule~\citep{gdn2} and read out with the query (\cref{app:state}).
In bf16 it takes the memory of 65 cached tokens per head, 65 times more than \method{}'s statistics.
It uses the same share correction and the same joint calibration.

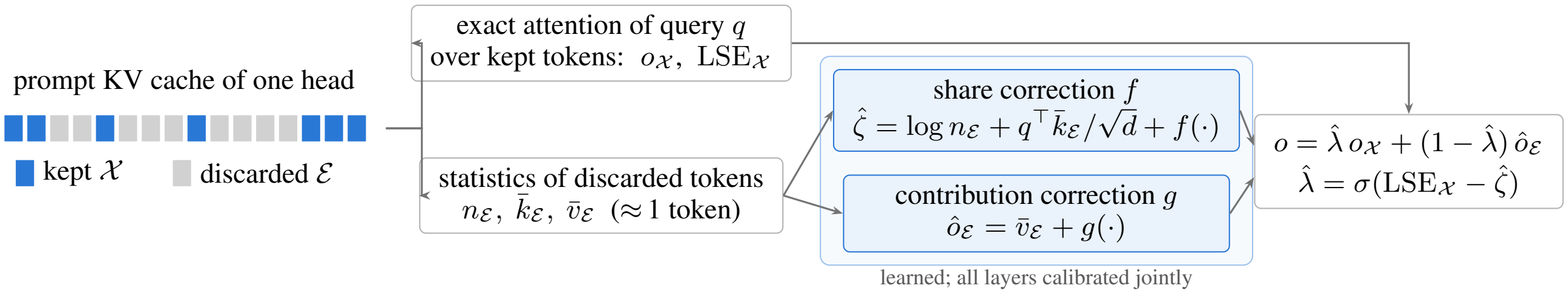
\begin{figure*}[t]
\centering
\resizebox{\textwidth}{!}{\input{figures/overview}}
\caption{One attention head with \method{}. Attention over the kept tokens (blue) is exact; the discarded tokens (gray) are represented by their number, mean key and mean value. Two small networks correct the estimated share ($f$) and contribution ($g$) of the discarded tokens; they are trained jointly across all layers. With $f=g=0$ this is RazorAttention's compensation token.}
\label{fig:overview}
\end{figure*}

%% file: figures/overview.tex
\begin{tikzpicture}[
  font=\footnotesize,
  >={Stealth[length=3.5pt]},
  box/.style={draw=black!30, rounded corners=2pt, align=center, inner ysep=3pt, inner xsep=6pt, fill=white, minimum width=#1},
  box/.default=3.5cm,
  learn/.style={draw=calblue, rounded corners=2pt, align=center, inner ysep=3pt, inner xsep=6pt, fill=calblue!10, minimum width=#1},
  learn/.default=4.3cm,
  arr/.style={->, black!55, line width=0.6pt},
  tok/.style={minimum width=6.5pt, minimum height=9pt, inner sep=0pt, draw=white, line width=0.7pt, fill=black!18},
]
\foreach \i in {0,...,15} { \node[tok] (t\i) at (\i*0.255, 0) {}; }
\foreach \i in {0,1,4,8,13,14,15} { \node[tok, fill=calblue] at (t\i) {}; }
\node[anchor=south, align=center] at (1.9, 0.25) {prompt KV cache of one head};
\node[tok, fill=calblue, anchor=west] (lk) at (0.0,-0.5) {};
\node[anchor=west, inner sep=2pt] at (lk.east) {kept $\Xset$};
\node[tok, anchor=west] (ld) at (1.75,-0.5) {};
\node[anchor=west, inner sep=2pt] at (ld.east) {discarded $\Eset$};

\node[box] (att) at (6.55, 0.95) {exact attention of query $q$\\ over kept tokens: \ $\oX$, \ $\LSE_\Xset$};
\node[box] (stat) at (6.55, -0.75) {statistics of discarded tokens\\ $n_\Eset,\ \bar k_\Eset,\ \bar v_\Eset$ \ ($\approx$\,1 token)};

\node[learn] (f) at (11.4, 0.2) {share correction $f$\\ $\hat\zeta=\log n_\Eset+q^\top\bar k_\Eset/\sqrt d+f(\cdot)$};
\node[learn] (g) at (11.4, -0.95) {contribution correction $g$\\ $\hatoE=\bar v_\Eset+g(\cdot)$};
\begin{scope}[on background layer]
  \node[draw=calblue!45, rounded corners=3pt, fill=calblue!4, fit=(f)(g), inner sep=4pt,
        label={[font=\scriptsize, text=black!65, inner sep=1pt]below:learned; all layers calibrated jointly}] (lbox) {};
\end{scope}

\node[box=2.9cm] (mix) at (15.55, -0.37) {$o=\hat\lambda\,\oX+(1-\hat\lambda)\,\hatoE$\\[1pt] $\hat\lambda=\sigma(\LSE_\Xset-\hat\zeta)$};

\draw[arr] (4.15,0) -- (4.55,0) |- (att.west);
\draw[arr] (4.15,0) -- (4.55,0) |- (stat.west);
\draw[arr] (stat.east) -- (f.west);
\draw[arr] (stat.east) -- (g.west);
\draw[arr] (att.east) -- (mix.north |- att.east) -- (mix.north);
\draw[arr] (f.east) -- ([yshift=5pt]mix.west);
\draw[arr] (g.east) -- ([yshift=-5pt]mix.west);
\end{tikzpicture}

%% file: sections/experiments.tex
\section{Experiments}
\label{sec:experiments}

We first show that compensation must be calibrated jointly (\cref{sec:exp-joint}) and ask what the calibration repairs (\cref{sec:exp-mech}).
We then add \method{} to eviction methods (\cref{sec:exp-main}), including when later questions are unknown at compression time (\cref{sec:exp-shift}), and repeat the main comparisons on \mbox{Qwen3-8B} and \mbox{Llama-3.1-8B} (\cref{sec:exp-scale}).

\subsection{Setup}
\label{sec:exp-setup}

\paragraph{Models and data.}
We develop on \mbox{Qwen3-0.6B-Base}~\citep{qwen3} (28 layers, 8 KV heads per layer, head dimension 128) and test scaling on \mbox{Qwen3-8B-Base} (36 layers); weights stay frozen.
Contexts have $N=8{,}192$ tokens.
Except in \cref{sec:exp-joint}, the cache is compressed once, after a prompt made of all but the last 1,024 tokens, as in SnapKV and KVzip.
Each method keeps part of the prompt's cache; the 1,024 tokens that follow are scored with their own keys and values kept in full.
Budgets are fractions of the prompt's cache.
The first 4 tokens (``attention sinks''~\citep{streamingllm}) are always kept, and methods that keep a recent window keep the last $W=256$ prompt tokens.
Compensation networks are trained on PG-19 training books~\citep{compressive}.
Our validation and test books are two disjoint halves of PG-19's test split (50 books each): configuration choices use the first, reported results the second; the fresh held-out set of \cref{sec:exp-scale} is PG-19's official validation split.
WikiText-2 serves as out-of-domain text.

\paragraph{Metrics.}
The primary metric is the negative log-likelihood (NLL, in nats) of \emph{key tokens}~\citep{longppl}: tokens among the last 1,024 of a document whose prediction depends on distant context.
They are identified once per document with the full model and scored identically for every method.
Whole-document NLL hides most of the damage that compression does.
On \mbox{Qwen3-0.6B}, keeping only a 256-token sliding window in six layers raises overall NLL by only \prelim{0.05} nats but key-token NLL from \prelim{0.70} to \prelim{1.85}, while single-needle retrieval is unaffected (\prelim{1.00}).
Synthetic tasks are scored by exact match: retrieval of one key, several keys or several values from a long haystack~\citep{ruler}, variable tracking, common-word extraction, and a multi-turn task that asks for several facts in successive turns after the cache has been compressed.

\paragraph{Memory and baselines.}
Memory is counted in token-equivalents per KV head, the memory of one cached token's key and value.
Every comparison uses the same memory for the compressed prompt, including statistics and states.
The baselines are StreamingLLM~\citep{streamingllm}, SnapKV~\citep{snapkv}, CAKE~\citep{cake}, RazorAttention~\citep{razorattention}, LightTransfer~\citep{lighttransfer} and KVzip~\citep{kvzip}, plus training-free compensation by a mean token, MomentKV-style moments~\citep{momentkv} and ResKV centroids~\citep{reskv}.
All are our reimplementations in one framework, tuned on validation books with comparable effort (\cref{app:baselines}).

\paragraph{Protocol.}
The decision rule of every test was committed to a version-controlled plan before its results existed (pre-registered).
On 30 November 2026 we registered on OSF the commit hash of this record, which fixes the content of every earlier entry as of that date (though not when each was written), together with the rules of the tests then pending; later tests are registered there before they run.\footnote{\linksword{} to all registrations are in \cref{app:record}.}
\Cref{app:record} lists every test, including failures, and every amendment.
Each claim is evaluated once on the test set. \method{} itself was developed on \mbox{Qwen3-0.6B} (\cref{app:record}, test 7), so the \mbox{Qwen3-8B} tests are confirmatory.
Differences are paired over documents or examples, with 95\% bootstrap intervals (10,000 resamples).
A method beats a baseline if the lower bound of its key-token NLL gain is above zero and its exact match on the deciding tasks is at most 0.05 worse (point estimate), or the other way round.
A task is deciding if full attention solves it (exact match $\ge0.8$) and StreamingLLM at the same budget clearly fails it.
Tests use 20 books and 20 examples per task.

\subsection{Compensation must be calibrated jointly}
\label{sec:exp-joint}

We first ask how compensation should be trained, in a controlled setting.
Unlike in the rest of the paper, six layers of \mbox{Qwen3-0.6B} process the whole document with a sliding window: each query sees only the sinks and its 256 most recent tokens, and a state summarizes the tokens that have left the window.
The other 22 layers are exact.
The six layers receive extra memory, spent either on more window tokens or on a recurrent state (\cref{sec:method-bank}).
We ask whether a summary of the discarded tokens is worth more than the same memory spent on more recent tokens (\cref{tab:worth-full}).

\paragraph{Fitting layer by layer fails.}
Fitted to reproduce its own layer's attention output, given inputs from the uncompressed model, the state looks good: in each layer it removes about half of the error that an equal-memory window extension leaves (\cref{tab:forms}).
With the six layers compressed together, this advantage disappears, and fitting each layer on inputs from the already-compressed earlier layers instead recovers only \prelim{9\%} of the gap to joint calibration (key-token NLL \prelim{1.74}, against \prelim{1.77} layer by layer and \prelim{1.42} jointly; validation, registered).
The same happens with a different compensation: a learned correction of ResKV's centroids on top of CAKE, fitted layer by layer, leaves key-token NLL unchanged (\prelim{2.182} vs.\ \prelim{2.182}, validation), while the same correction trained jointly lowers it to \prelim{2.012}.
For LESS~\citep{less}, a published compensation whose layer-by-layer fit already helps, joint calibration (registered) lowers key-token NLL by a further \prelim{0.34} on the fresh held-out set (CI [\prelim{0.26}, \prelim{0.43}]; exact match mixed; \cref{app:record}, test 29).

\paragraph{Joint calibration works and replicates.}
Calibrated jointly, the same state beats the equal-memory window by 0.19--0.24 nats in three runs, and beats a window extension three times its size.
It holds on WikiText-2 (\prelim{0.14} nats, CI [\prelim{0.07}, \prelim{0.21}]), so it is not adaptation to the training books.

\subsection{What joint calibration repairs}
\label{sec:exp-mech}

\begin{figure}[t]
\centering
\includegraphics[width=\linewidth]{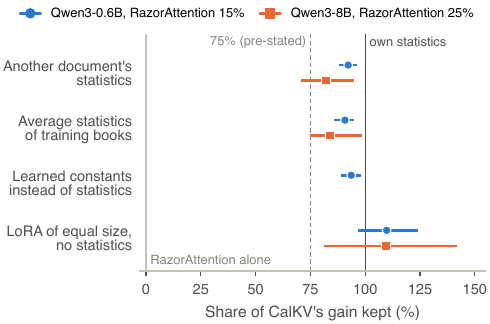}
\caption{Share of \method{}'s key-token NLL gain over RazorAttention that is kept when each head's own statistics are replaced (validation, 95\% intervals). 75\% is the threshold we fixed in advance for reading the gain as not restoring the discarded content.}
\label{fig:mech}
\end{figure}

If \method{} restored what eviction discards, its gain should depend on the discarded tokens' statistics.
We tested this with controls registered in advance, on validation books, for RazorAttention at 15\% on \mbox{Qwen3-0.6B} and at 25\% on \mbox{Qwen3-8B} (\cref{fig:mech}).
Given each head's count, mean key and mean value from another document, \method{} keeps \prelim{92\%} of its gain on \mbox{Qwen3-0.6B} (CI [\prelim{88}, \prelim{96}]) and \prelim{82\%} on \mbox{Qwen3-8B} (CI [\prelim{71}, \prelim{95}]); given the average statistics of 16 training books, it keeps \prelim{91\%} and \prelim{84\%}.
A LoRA adapter on the query, key, value and output projections of every layer (as many parameters as \method{}), trained with the same objective on the evicted model but given no statistics, matches \method{} on both models (\prelim{110\%} of its gain on \mbox{Qwen3-0.6B}, CI [\prelim{97}, \prelim{124}]; \prelim{109\%} on \mbox{Qwen3-8B}, CI [\prelim{81}, \prelim{142}]).
A calibration trained throughout with other documents' statistics is as good as \method{} (\prelim{100\%} of its gain on \mbox{Qwen3-0.6B}, CI [\prelim{96}, \prelim{104}]).
With per-head constants learned in place of the statistics, so that no information about the document enters, it keeps \prelim{94\%} on \mbox{Qwen3-0.6B} (CI [\prelim{89}, \prelim{98}]).
The document's own statistics still add a small, significant part: \prelim{0.07} nats on \mbox{Qwen3-0.6B} (CI [\prelim{0.03}, \prelim{0.12}]) and \prelim{0.05} on \mbox{Qwen3-8B} (CI [\prelim{0.01}, \prelim{0.09}]), \prelim{8\%} and \prelim{18\%} of the gain.
On the \mbox{Qwen3-8B} test set (registered), the shuffled and the average statistics keep \prelim{82\%} [\prelim{73}, \prelim{93}] and \prelim{77\%} [\prelim{68}, \prelim{87}] of the gain on RazorAttention at 25\%, and \prelim{82\%} [\prelim{70}, \prelim{96}] and \prelim{87\%} [\prelim{79}, \prelim{98}] on CAKE at 10\%.
On \mbox{Qwen3-14B} they keep \prelim{83\%} and \prelim{75\%}; by our pre-stated rule the content-dependent part does not grow beyond 8B (\cref{app:record}, test 24).
By the point-estimate rule we fixed in advance (at least 75\% of the gain kept), most of what joint calibration repairs does not depend on the discarded content; on \mbox{Qwen3-8B}, the intervals reach into the range we called mixed.
Nor is it a fixed shift: in a registered direct measurement on \mbox{Qwen3-0.6B}, only \prelim{8\%} (CI [\prelim{6}, \prelim{11}]) of \method{}'s reduction of the layer outputs' error is predictable from the full model's hidden states by a linear map fitted on other books, which by our pre-stated reading contradicts a systematic shift (test 24; \cref{tab:explanations} lists the explanations ruled out).

\begin{figure*}[t]
\centering
\includegraphics[width=\textwidth]{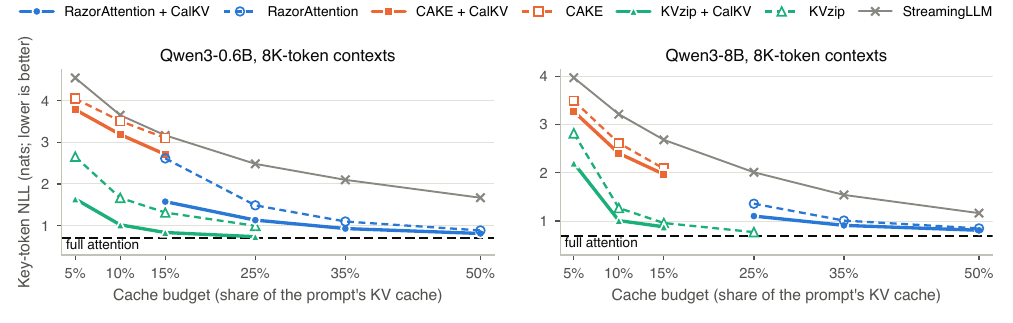}
\caption{Key-token NLL against cache budget on test books (lower is better). Solid lines and filled markers: with \method{}; dashed lines and open markers: the same eviction method without it. RazorAttention cannot reach budgets below about 13\% (0.6B) or 20\% (8B) of the cache, so there \method{} is added to CAKE, which is shown only at 5--15\% (at 15\% on \mbox{Qwen3-0.6B} exploratory; \cref{app:record}, test 10). KVzip is the version matched to the official code (\cref{app:baselines}), with \method{} at 5--25\% on 0.6B and 5--15\% on 8B (the largest budget of each reported, not tested). Exact values are in \cref{tab:budgets,tab:scale8b-full}.}
\label{fig:budgets}
\end{figure*}

\paragraph{The output correction carries the gain.}
Trained separately (RazorAttention at 15\%, validation), the contribution correction $g$ alone recovers \prelim{98.6\%} of \method{}'s gain and the share correction $f$ alone \prelim{15\%}: once the output is corrected, the first-order share suffices (\cref{eq:absorb}).
With exploratory oracles (\cref{app:oracle}), the exact share or contribution alone closes only \prelim{28\%} or \prelim{14\%} of the gap to full attention, and the exact contribution in place of \method{}'s costs \prelim{0.69} nats: \method{}'s contribution is not an estimate of the discarded tokens' contribution.

\paragraph{More memory of the discarded tokens adds nothing.}
\label{sec:exp-state}
If lost content were the bottleneck, storing more of it should help.
It does not: the recurrent state stores 65 times more than \method{}'s statistics, yet the two are indistinguishable at 15\% (difference \prelim{0.04}, CI [\prelim{$-0.01$}, \prelim{0.10}]), also after three times the training (test 20), and banks of states do not pay off (\cref{tab:forms}, \cref{app:alloc}).
Split by whether evidence was kept (registered), the gain is never significantly larger where it was evicted, though on \mbox{Qwen3-8B} with RazorAttention it leans that way (\cref{app:evidence}).

\paragraph{\method{} or an adapter?}
An adapter is a valid alternative: on the \mbox{Qwen3-8B} test set it gains \prelim{0.31} nats over RazorAttention, against \method{}'s \prelim{0.26} (CI of the difference [\prelim{$-0.01$}, \prelim{0.11}]).
Added to the adapter, \method{} gains a further \prelim{0.04} nats (CI [\prelim{0.02}, \prelim{0.07}]; test 22), about the size of the part of its gain that depends on the document's own statistics (\prelim{0.05}): consistent with the adapter learning the part of the repair that does not depend on the document, and the statistics supplying the rest, as a registered follow-up confirms (test 34).
We present \method{} because it leaves the model's weights untouched and starts at RazorAttention's compensation token; an unmerged adapter decodes as slowly, and merging it needs a second copy of the attention weights (\prelim{2.8}\,GiB on \mbox{Qwen3-8B}, \cref{app:speed}).

\subsection{\method{} on eviction methods}
\label{sec:exp-main}

\paragraph{Training-free compensation adds little.}
On validation books at 15\%, a mean token, ResKV or moments move CAKE's key-token NLL from \prelim{2.25} only to \prelim{2.18}--\prelim{2.36}, and correcting the mean token's share with the key variance (\cref{prop:summary}) makes it far worse (\prelim{3.85}--\prelim{5.85}).

\paragraph{Main results.}
On the test set at 15\% of the cache (\cref{tab:main15} in \cref{app:results}), \method{} lowers RazorAttention's key-token NLL from \prelim{2.61} to \prelim{1.58}, a gain of \prelim{1.04} nats (CI [\prelim{0.83}, \prelim{1.24}]).
Exact match on the deciding tasks rises by \prelim{0.06} (CI [\prelim{0.02}, \prelim{0.09}]), and multi-turn accuracy from \prelim{0.70} to \prelim{0.91}; multi-key retrieval falls slightly (\prelim{0.95} to \prelim{0.90}).
On CAKE at 15\%, a jointly calibrated state lowers key-token NLL by \prelim{0.31} (CI [\prelim{0.18}, \prelim{0.45}]).
Below 15\%, where RazorAttention's protected heads alone exceed the budget, we test \method{} on CAKE.
It lowers key-token NLL by \prelim{0.26} at 5\% (CI [\prelim{0.18}, \prelim{0.35}]) and \prelim{0.32} at 10\% (CI [\prelim{0.22}, \prelim{0.44}]), and raises exact match on the deciding tasks by \prelim{0.17} and \prelim{0.12}; at 5\%, single-needle retrieval rises from \prelim{0.15} to \prelim{0.50}.

\paragraph{KVzip.}
KVzip~\citep{kvzip}, which keeps the tokens from which the model can best reconstruct the context (at the cost of an extra pass over it), is the strongest selector we tested: on its own it has a lower key-token NLL than RazorAttention + \method{} at every budget (\prelim{1.29} vs.\ \prelim{1.58} at 15\%).
At 15\%, KVzip + \method{} lowers key-token NLL by a further \prelim{0.48} nats (CI [\prelim{0.32}, \prelim{0.68}]) to \prelim{0.81}, closing \prelim{82\%} of KVzip's gap to full attention, and raises exact match on the deciding tasks by \prelim{0.19} (CI [\prelim{0.15}, \prelim{0.23}]); multi-value retrieval doubles (\prelim{0.41} to \prelim{0.81}), making it the best method we tested at this budget (\cref{tab:main15}).
A version matched to the official code, tested wherever it falls short of full attention (registered; \cref{app:record}, test 31), gives the same picture: \method{} lowers its key-token NLL by \prelim{0.48}--\prelim{1.01} nats at 5--15\% on \mbox{Qwen3-0.6B} and \prelim{0.26}--\prelim{0.62} at 5--10\% on \mbox{Qwen3-8B}, raises multi-turn exact match at 5\% from \prelim{0.14} to \prelim{0.77} (0.6B), and adds \prelim{2.3} RULER points (8B, 10\%).

\paragraph{Larger budgets.}
As the budget grows, RazorAttention keeps more tokens and the gain from \method{} shrinks (\cref{fig:budgets}): \prelim{1.04} nats at 15\%, \prelim{0.35} at 25\%, \prelim{0.17} at 35\% and \prelim{0.07} at 50\%, each passing its pre-registered test (\cref{tab:budgets}).
At every budget from 5\% to 50\%, \method{} on RazorAttention, or on CAKE where RazorAttention cannot run, has a lower key-token NLL than every baseline except KVzip (\cref{tab:budgets}); the gain holds on WikiText-2 and across calibration seeds (\cref{app:results}).
\paragraph{A fresh held-out set.}
On PG-19's official validation split (48 books with key tokens) and new synthetic examples (100 per task), registered before it ran and never used before, all four \mbox{Qwen3-0.6B} tests pass: \method{} gains \prelim{0.92} nats on RazorAttention at 15\% (CI [\prelim{0.80}, \prelim{1.05}]) and \prelim{0.42} at 25\% (CI [\prelim{0.33}, \prelim{0.51}]), and \prelim{0.21} and \prelim{0.25} on CAKE at 5\% and 10\% (CIs [\prelim{0.14}, \prelim{0.29}] and [\prelim{0.18}, \prelim{0.34}]), with exact match on the deciding tasks up by \prelim{0.03}--\prelim{0.14}.

\subsection{When later questions are unknown}
\label{sec:exp-shift}

Query-aware methods such as SnapKV and CAKE choose what to keep using the question visible at compression time, so tokens that later questions need may already be gone~\citep{scbench,queryvis}.
We place four facts in different quarters of the context and ask for them in successive turns, compressing the cache either after the first question or before any question (\cref{tab:shift} in \cref{app:results}).

With no question at compression time, CAKE and SnapKV fail completely, because the recent queries they use to score tokens contain only context.
RazorAttention, whose retrieval heads do not depend on the question, degrades least.
\method{} raises its accuracy in this setting from \prelim{0.51} to \prelim{0.75} (gain \prelim{0.24}, CI [\prelim{0.16}, \prelim{0.31}]) and loses nothing when the question is hidden.
It is also far above the question-independent KVzip (\prelim{0.24}; gain \prelim{0.51}, CI [\prelim{0.41}, \prelim{0.61}]), even though KVzip has the lower key-token NLL.
Added to KVzip (registered), \method{} raises it from \prelim{0.24} to \prelim{0.90} (CI of the gain [\prelim{0.55}, \prelim{0.78}]), the best result in this setting; the version matched to the official code goes from \prelim{0.41} to \prelim{0.91} (test 31).
On the fresh held-out set (100 examples per task), RazorAttention + \method{} answers \prelim{0.80} against \prelim{0.44} for RazorAttention and \prelim{0.27} for KVzip, and KVzip + \method{} \prelim{0.92}.

\subsection{Scaling to \mbox{Qwen3-8B} and longer contexts}
\label{sec:exp-scale}

We repeated the main comparisons on \mbox{Qwen3-8B-Base} without re-tuning: RazorAttention at 25--50\% and CAKE at 5--15\%.
At 8K tokens, \method{} passes all six pre-registered tests (\cref{fig:budgets}, \cref{tab:scale8b-full}).
On RazorAttention the gain is \prelim{0.26} nats at 25\% and shrinks with the budget, as on 0.6B; it closes \prelim{38\%}, \prelim{30\%} and \prelim{24\%} of the gap to full attention at 25\%, 35\% and 50\%.
Three calibration seeds give \prelim{0.256}--\prelim{0.295}.
On a fresh held-out set, registered before it ran (50 never-used PG-19 books, 100 examples per task), the gains replicate: \prelim{0.260} nats on RazorAttention at 25\% (CI [\prelim{0.19}, \prelim{0.33}]; test set \prelim{0.256}) and \prelim{0.146} on CAKE at 10\% (CI [\prelim{0.10}, \prelim{0.20}]; test set \prelim{0.212}), with exact match unchanged.
On a second model family, \mbox{Llama-3.1-8B}, \method{} gains \prelim{0.28} nats on RazorAttention at 25\% (CI [\prelim{0.19}, \prelim{0.36}]; exact match \prelim{+0.016}, CI [\prelim{0.006}, \prelim{0.028}]) and \prelim{0.18} on CAKE at 10\% (CI [\prelim{0.10}, \prelim{0.26}]); on \mbox{Llama-3.2-1B}, \prelim{0.35} and \prelim{0.18} (\cref{app:record}, test 28); on \mbox{Qwen3-14B}, \prelim{0.23} on RazorAttention at 25\% (CI [\prelim{0.13}, \prelim{0.36}]; test 24).
On CAKE, below RazorAttention's range, \method{} gains \prelim{0.12}--\prelim{0.22} nats and never lowers exact match on the deciding tasks as a whole, but closes only \prelim{8}--\prelim{11\%} of the gap to full attention.
It improves language modelling more than exact recall: neither compressed method nears full attention on multi-value retrieval or variable tracking.
\paragraph{Longer contexts.}
At 16K tokens (1,024-token window) and, for RazorAttention, at 32K (2,048; \cref{app:record}, tests 11 and 19), all three tests pass (\cref{tab:scale8b-full}): on RazorAttention at 25\%, \method{} gains \prelim{0.34} nats at 16K (CI [\prelim{0.25}, \prelim{0.45}]) and \prelim{0.32} at 32K (CI [\prelim{0.20}, \prelim{0.44}]), \prelim{41\%} of the gap to full attention at both lengths (\prelim{38\%} at 8K); on CAKE at 10\% it gains \prelim{0.26} at 16K (CI [\prelim{0.15}, \prelim{0.39}]); exact match is unchanged or slightly higher.
Unchanged 8K calibrations keep \prelim{75}--\prelim{92\%} of them.
\paragraph{A standard benchmark.}
On RULER~\citep{ruler}, decoding from a truly compressed cache, \method{} improves all three eviction methods tested beyond the pre-registered superiority threshold (\cref{tab:ruler}).
At 16K tokens it adds \prelim{1.21} points to RazorAttention (CI [\prelim{0.77}, \prelim{1.65}]) and \prelim{1.34} to CAKE (CI [\prelim{0.59}, \prelim{2.07}]); at 8K it adds \prelim{1.21} (CI [\prelim{0.85}, \prelim{1.60}]), \prelim{1.83} (CI [\prelim{1.08}, \prelim{2.60}]) and, to KVzip, \prelim{2.29} (CI [\prelim{1.72}, \prelim{2.88}]).
The gains come mostly from variable tracking, multi-value retrieval and common-word extraction (\cref{tab:ruler-full}).
On the post-trained \mbox{Qwen3-8B} at 25\%, RazorAttention drops \prelim{1.5} points below full attention, RazorAttention + \method{} \prelim{1.1} and KVzip \prelim{0.2} with or without \method{}; the gate of \citet{gatingevict}, the closest end-to-end competitor, drops \prelim{0.8} in its own protocol (\cref{app:record}, tests 23--24).
On six English QA datasets of LongBench (registered, same model), \method{} is non-inferior on RazorAttention at 25\% (F1 \prelim{+0.40}, CI [\prelim{$-0.08$}, \prelim{0.95}]) and superior on CAKE at 10\% (\prelim{+0.43}, CI [\prelim{0.15}, \prelim{0.75}]); both eviction methods already stay within about one point of full attention there (\prelim{42.6}).

\begin{table}[t]
\centering
\small
\caption{RULER on \mbox{Qwen3-8B-Base}: average over 13 tasks, 100 examples each, official generators and metrics, greedy decoding from a compressed cache; the better of each pair in bold. KVzip is the version matched to the official code, tested at 8K only.}
\label{tab:ruler}
\setlength{\tabcolsep}{5pt}
\begin{tabular}{@{}lcc@{}}
\toprule
Method & 8K tokens & 16K tokens \\
\midrule
Full attention & \prelim{94.0} & \prelim{92.3} \\
\midrule
RazorAttention + \method{} (25\%) & \best{\prelim{91.8}} & \best{\prelim{88.8}} \\
RazorAttention (25\%) & \prelim{90.6} & \prelim{87.6} \\
\midrule
CAKE + \method{} (10\%) & \best{\prelim{68.9}} & \best{\prelim{69.9}} \\
CAKE (10\%) & \prelim{67.1} & \prelim{68.6} \\
\midrule
KVzip + \method{} (10\%) & \best{\prelim{86.7}} & -- \\
KVzip (10\%) & \prelim{84.4} & -- \\
\bottomrule
\end{tabular}
\end{table}

%% file: sections/limitations.tex
\section{Limitations}
\label{sec:limitations}

Most results use 8K-token contexts; on \mbox{Qwen3-8B} we test up to 32K tokens (32K only with RazorAttention) and, of standard long-context benchmarks, only RULER and six LongBench datasets. The largest model is \mbox{Qwen3-14B}, with one method and budget.
The evidence that the repair depends little on the discarded content comes from three models and two eviction methods; that it is not a fixed shift, from a linear map on one model and method (not interpretable on \mbox{Qwen3-8B}); a fixed nonlinear correction is not ruled out.
\method{}'s gains are small on CAKE, whose damage falls mostly on tokens whose evidence it evicted (exploratory, \cref{app:evidence}); on \mbox{Qwen3-8B} it adds only 0.07--0.08 nats to KVzip at 15\%, already close to full attention (0.26--0.62 at 5--10\%).
We run RazorAttention well below its designed regime (its window rule keeps about half of an 8K cache), where our gains are largest, and KVzip without the chat template its prompt was designed for (\cref{app:baselines}).
Each eviction method needs its own calibration.
\method{}'s readout adds 3--9\,ms per decoding step on \mbox{Qwen3-8B} at batch size 1 (7--32\%, most with CAKE's short steps) and at most 3.6\% at batch size 32 (\cref{app:speed}).
Most synthetic tasks use 20 examples (100 on the held-out set and RULER), so only large exact-match differences are detectable, and all baselines are our reimplementations (\cref{app:baselines}).

%% file: sections/conclusion.tex
\section{Conclusion}
\label{sec:conclusion}

Our learned compensations help only if all compressed layers are calibrated jointly. What this calibration repairs depends little on the discarded content, yet, on \mbox{Qwen3-0.6B}, is not a fixed linear shift; which document features determine it remains open.
Gains are smallest on CAKE, whose damage falls mostly on tokens whose evidence it evicted.
\label{sec:end-main}%

%% file: sections/statements.tex
\section*{Impact Statement}
This work aims to reduce the memory needed to serve long inputs with pretrained language models.
Lower memory can reduce the hardware cost and energy of inference, and can make long-context models usable on smaller devices.
Compression also changes model behaviour in ways that aggregate metrics can hide.
In our experiments, compressed models lose some exact recall of discarded content even when their language-modelling loss improves (\cref{sec:exp-scale}).
Applications that rely on exact recall should measure it directly.
Beyond this, we see no societal consequences specific to this work beyond those of language models in general.

\section*{AI Disclosure Statement}
Generative AI tools were used in this research.
AI coding agents (Claude, Anthropic) were used to propose and critique ideas and experimental designs, write experiment code, run the experiments under \theauthorsposs{} direction, analyse results, search the literature and draft the text, which \theauthors{} reviewed and revised.
We guarded against errors in AI-produced results in five ways.
First, the decision rule for every test was written down and confirmed by \theauthors{} before the test's results existed (\cref{app:record}).
Second, every number in the paper is produced by code and stored in a result file, and the paper's source names the file for each number.
Third, for each test, our method's result was committed to version control before the competing methods' results were read, except where a baseline prompted or selected the test (tests 13 and 31) and in two incidents disclosed in \cref{app:record} (tests 15 and 18).
Fourth, every result was checked against its result files by a separate agent session that did not run the experiments, and selected evaluations were repeated on a second device, with identical results to four decimals.
Fifth, failed tests, deviations from plan and operational incidents are reported in \cref{app:record}.

%% file: sections/appendix.tex
\section{Keeping versus summarizing: bounds and proofs}
\label{app:proofs}

\paragraph{The contribution can absorb errors in the share.}
By \cref{eq:err}, for any share estimate $\hat\lambda$, the output is exact if the compensation returns
\begin{equation}
\hatoE^{*}=\oE+\frac{\lambda-\hat\lambda}{1-\hat\lambda}\,\big(\oX-\oE\big).
\label{eq:absorb}
\end{equation}

\paragraph{Keeping more tokens.}
Suppose a subset $S\subseteq\Eset$ of the discarded tokens is kept as well.
Applying \cref{prop:decomp} to the kept set $\Xset\cup S$ gives the exact error
\begin{equation}
\|o-\ofull\|=(1-\lambda)\,\tau_S\,\big\|o_{\Xset\cup S}-o_{\Eset\setminus S}\big\|,\qquad
\tau_S=\textstyle\sum_{j\in\Eset\setminus S}p_j ,
\label{eq:selection}
\end{equation}
where $p_j$ is the softmax over $\Eset$ alone.
Keeping tokens therefore reduces the error in proportion to the share of the discarded attention they capture; if that attention is spread over about $n_{\text{eff}}$ tokens, keeping $k$ more captures roughly a fraction $k/n_{\text{eff}}$ of it.

\paragraph{Summarizing.}
Write $n=|\Eset|$, the discarded scores as $s_j=\bar s+\delta_j$ around their mean, and $B=\max_j|\delta_j|$.
Let $\bar k,\bar v$ be the mean key and value of the discarded tokens, $C=\frac1n\sum_j(v_j-\bar v)(k_j-\bar k)^\top$ their cross-covariance, and $\Sigma_k$ the key covariance.
Let $\LSE^{(2)}_\Eset=\log n+q^\top\bar k/\sqrt d+\frac{1}{2d}\,q^\top\Sigma_k\,q$.

\begin{proposition}[Second-order summary]
\label{prop:summary}
If $B\le 1$, then
\begin{align}
\Big\|\oE-\big(\bar v+C\,q/\sqrt d\big)\Big\| &\le \tfrac{3e}{2}\,B^2\;\tfrac1n\textstyle\sum_j\|v_j-\bar v\| ,\label{eq:summary-out}\\
\big|\LSE_\Eset-\LSE^{(2)}_\Eset\big| &\le 1.4\,B^3 .\label{eq:summary-mass}
\end{align}
\end{proposition}
The proof is a Taylor expansion of the softmax weights around uniform weights.
We use the bound to explain what a fixed summary can capture, not as a guarantee: real discarded attention lies outside its range (\cref{sec:keep-or-summarize}).
Keeping tokens works when the discarded attention is concentrated, a summary when it is spread almost evenly.

\paragraph{Proof of \cref{prop:decomp}.}
Write $Z_{\mathcal S}=\sum_{j\in\mathcal S}e^{s_{tj}}=e^{\LSE_{\mathcal S}}$.
Since $\Xset_t$ and $\Eset_t$ partition the visible keys,
\[
\ofull=\frac{\sum_{j\in\Xset}e^{s_{tj}}v_j+\sum_{j\in\Eset}e^{s_{tj}}v_j}{Z_\Xset+Z_\Eset}
=\frac{Z_\Xset}{Z_\Xset+Z_\Eset}\,\oX+\frac{Z_\Eset}{Z_\Xset+Z_\Eset}\,\oE ,
\]
and $Z_\Xset/(Z_\Xset+Z_\Eset)=\sigma(\LSE_\Xset-\LSE_\Eset)$.
For the error identity, subtract \cref{eq:decomp} from $\hat\lambda\oX+(1-\hat\lambda)\hatoE$:
\[
\hat\lambda\oX+(1-\hat\lambda)\hatoE-\lambda\oX-(1-\lambda)\oE
=(\hat\lambda-\lambda)\oX+(1-\hat\lambda)\hatoE-(1-\lambda)\oE ,
\]
and adding and subtracting $(1-\hat\lambda)\oE$ gives $(\hat\lambda-\lambda)(\oX-\oE)+(1-\hat\lambda)(\hatoE-\oE)$. \hfill$\square$

\paragraph{Proof of \cref{eq:selection}.}
Apply \cref{prop:decomp} with retained set $\Xset\cup S$ and evicted set $\Eset\setminus S$, using the hybrid that keeps $\Xset\cup S$ exactly and discards the rest ($\hat\lambda=1$).
The error is $(1-\lambda')\|o_{\Xset\cup S}-o_{\Eset\setminus S}\|$ with $1-\lambda'=Z_{\Eset\setminus S}/(Z_\Xset+Z_\Eset)$.
Since $Z_{\Eset\setminus S}=\tau_S Z_\Eset$ and $Z_\Eset/(Z_\Xset+Z_\Eset)=1-\lambda$, we get $1-\lambda'=(1-\lambda)\tau_S$. \hfill$\square$

\paragraph{Proof of \cref{prop:summary}.}
Let $u_j=1/n$ and $r(\delta)=e^\delta-1-\delta\ge0$, so that $|r(\delta)|\le\tfrac{\delta^2}{2}e^{|\delta|}\le\tfrac e2B^2$ for $|\delta|\le B\le1$.
Since $\sum_ju_j\delta_j=0$, the normalizer is $A=\sum_ju_je^{\delta_j}=1+\bar r\ge1$ with $\bar r=\sum_ju_jr(\delta_j)$, and $p_j=u_je^{\delta_j}/A$.
Define $w_j=p_j/u_j-1-\delta_j=\big(r(\delta_j)-\bar r(1+\delta_j)\big)/A$.
Then $|w_j|\le\tfrac e2B^2+\tfrac e2B^2(1+B)\le\tfrac{3e}{2}B^2$.
Because $\sum_jp_j=\sum_ju_j=1$ and $\sum_ju_j\delta_j=0$, we have $\sum_ju_jw_j=0$, and therefore
\[
\oE-\bar v-\sum_ju_j\delta_j(v_j-\bar v)=\sum_ju_jw_j(v_j-\bar v).
\]
The left-hand sum equals $C\,q/\sqrt d$, because $\delta_j=(k_j-\bar k)^\top q/\sqrt d$.
Taking norms gives \cref{eq:summary-out}.
For the mass, $\LSE_\Eset=\log n+\bar s+\log A$ with $\bar s=q^\top\bar k/\sqrt d$.
Write $\bar r=\tfrac12V+\rho$, where $V=\sum_ju_j\delta_j^2=q^\top\Sigma_kq/d$ and $|\rho|\le\tfrac e6B^3$, since $|e^\delta-1-\delta-\delta^2/2|\le\tfrac{|\delta|^3}{6}e^{|\delta|}$.
Using $|\log(1+x)-x|\le x^2/2$ for $x\ge0$ and $\bar r\le\tfrac e2B^2$,
\[
\big|\log A-\tfrac12V\big|\le|\rho|+\tfrac{\bar r^2}{2}\le\tfrac e6B^3+\tfrac{e^2}{8}B^4\le\Big(\tfrac e6+\tfrac{e^2}{8}\Big)B^3<1.4\,B^3 .
\]
\hfill$\square$

\paragraph{Effective support of Gaussian scores.}
If the $\delta_j$ are i.i.d.\ $\mathcal N(0,\sigma^2)$ and $n$ is large, then $\sum_je^{\delta_j}\approx n e^{\sigma^2/2}$ and $\mathbb E_p[\delta]\approx\sigma^2$.
The entropy is therefore $H(p)=\log\sum_je^{\delta_j}-\mathbb E_p[\delta]\approx\log n-\sigma^2/2$, and $n_{\text{eff}}=e^{H}\approx n\,e^{-\sigma^2/2}$.
This approximation is used only for illustration in \cref{sec:keep-or-summarize}.

\section{Experimental record}
\label{app:record}

Decision rules for each test below were written down before the test's results existed.
For the tests listed here, that order is recorded in our version-controlled plan.
On 30 November 2026 at 18:01 UTC we registered the state of this record on OSF (commit \texttt{fb33fa6}, which fixes the content of every earlier entry as of that date, though not when each was written; SHA-256 of the plan file \texttt{bf7574fb\ldots}).
The same registration fixed the rules of four further tests before their deciding results existed: \method{} on KVzip on \mbox{Qwen3-0.6B} (whose KVzip baseline arm had already been run and seen, and prompted the test), RULER at 16K tokens, KVzip on \mbox{Qwen3-8B}, and RazorAttention at 32K tokens.
A second registration, at 18:14 UTC the same day (commit \texttt{6238caa}), fixed the rules of the mechanism controls, the layer-local comparisons, the held-out test set, the second model family, RULER at 8K tokens, LongBench, and the competitor comparisons, before any of them ran (the equal-memory comparisons with Attention Matching and SnapKV + VECTOR have not been run, for budget and time reasons; LongBench was moved into the sixth registration); a third, at 18:23 UTC (commit \texttt{7efda40}), added the comparison with \citet{gatingevict}.
A fourth, on 1 December 2026 at 07:03 UTC (commit \texttt{efc0a84}), added KVzip + \method{} on the query-shift tasks, reported without a pass/fail rule; a fifth, at 07:58 UTC (commit \texttt{799343b}), added the statistics controls on the \mbox{Qwen3-8B} test set, the kept-versus-evicted evidence analysis, \method{} combined with the adapter, and the larger-batch speed measurement; a sixth, on 2 December 2026 at 07:11 UTC (commit \texttt{11fc22f}), added a direct measurement of the shift, calibration transfer across budgets, a same-model comparison with \citet{gatingevict}, LongBench as registered in the second, and the statistics control on \mbox{Qwen3-14B}; a seventh, on 2 December 2026 at 20:30 UTC (commit \texttt{484984f}), amended the regression used to measure the shift, after a smoke run on validation books showed that the registered penalty grid did not regularize deep layers, and before any test book was used for it; an eighth, on 5 December 2026 at 05:45 UTC (commit \texttt{01b5029}), amended the training schedule of the jointly calibrated LESS arm after its first run did not train; a ninth, on 17 December 2026 at 19:04 UTC (commit \texttt{a740980}), added \method{} on a version of KVzip matched to the official code at 5--25\% of the cache, with the settings to be tested chosen mechanically from the KVzip baselines, and three further tests of what the correction repairs.
\linksword:
\url{https://osf.io/kexav/overview?view_only=afbdd4ecdd2b4a9baad3eb2b75380b6e} (first),
\url{https://osf.io/b5ewd/overview?view_only=920e18117fef4c42af0bcd5750a66236} (second),
\url{https://osf.io/f2v9e/overview?view_only=628f2d86c0e54d2f9042d81b63305f11} (third),
\url{https://osf.io/xkef2/overview?view_only=05eb062ff329445db8d706c835c6c0e6} (fourth),
\url{https://osf.io/zcb89/overview?view_only=3bd23771a7ee403d933ca5aa6b0a2c8d} (fifth),
\url{https://osf.io/w6q72/overview?view_only=869998b4446a4415991c1722b8ef92d2} (sixth),
\url{https://osf.io/3ukep/overview?view_only=487cdc4067134dd4a39a35be8ce546e5} (seventh),
\url{https://osf.io/5hjav/overview?view_only=8cac66e56ccb442d9b5386e4a77b698b} (eighth),
\url{https://osf.io/hqwsd/overview?view_only=588a910a59e544ca934252cfd0e94b28} (ninth).
We list every test, including failed ones, and every amendment, in the order they were run.
All use \mbox{Qwen3-0.6B-Base}, $N=8$K, $W=256$, 4 sinks, PG-19 test books (20) and 20 examples per synthetic task unless stated otherwise.

\paragraph{1. Layer-by-layer adapters (failed).}
Six layers (8, 12, 14, 24, 25, 26) were folded with adapters fitted layer by layer, and compared with equal-memory window extension.
Six variants were tested: one, two or three states, each with an fp32 or bf16 state.
All six failed the criterion: multi-turn gains were about +0.05 exact match, but key-token NLL was worse or tied (best: single bf16 state, \prelim{+0.006} [\prelim{$-0.10$}, \prelim{0.09}]).
The pre-registered fallback, folding only the KV heads with positive validation recovery, selected all 48 heads and was therefore identical; it also failed.
Two disclosures.
First, for the bf16 rows of this test the state was read out in fp32 while being charged bf16 memory, which slightly favours the fold; all later tests round the state to bf16.
Second, this test let any of the six variants pass without a multiplicity correction; since all six failed, the outcome is unaffected.

\paragraph{2. Joint calibration (passed).}
Same configuration, with the six layers' adapters calibrated jointly.
The recipe (joint vs.\ layer-local) was selected on validation books (key-token NLL \prelim{1.42} vs.\ \prelim{1.77}).
Test: \prelim{+0.23} [\prelim{0.13}, \prelim{0.31}] nats over the equal-memory window; multi-turn non-inferior.
Replications with two further seeds: \prelim{+0.19} [\prelim{0.09}, \prelim{0.28}] and \prelim{+0.24} [\prelim{0.16}, \prelim{0.32}].
Out-of-domain check on WikiText-2: \prelim{+0.14} [\prelim{0.07}, \prelim{0.21}].
Secondary: a jointly calibrated three-state bank did not beat its equal-memory window (\prelim{+0.06} [\prelim{$-0.07$}, \prelim{0.16}]).

\paragraph{3. Window extension plus state (passed).}
With 385 extra token-equivalents: \prelim{+0.12} [\prelim{0.05}, \prelim{0.18}] over the pure window extension.
Secondary, with 129: \prelim{+0.15} [\prelim{0.02}, \prelim{0.26}].
Key tokens were defined at $W=256$ for both arms, so that both are scored on identical tokens.

\paragraph{4. One calibration for all allocations (not adopted).}
The rule adopted a single calibration over randomly sampled allocations if its validation key-token NLL was within 0.03 nats of per-allocation calibration at two budgets.
It was \prelim{0.31} and \prelim{0.11} nats worse at the 15\% and 35\% budgets.
Amendment, made before any result of this check existed: the two deciding budgets were changed from \{the six-layer configuration, 15\%\} to \{15\%, 35\%\}.
The six-layer configuration is never produced by the allocator, so it would have tested a case the method never uses; it became a secondary check (\prelim{0.23} nats worse).
A second amendment followed from the outcome, also before any of our test results: with per-allocation calibration, each budget is evaluated with the allocation its adapters were calibrated for, instead of re-solving the allocation with recovery ratios re-estimated after calibration.

\paragraph{5. Test-set sweep of baselines.}
Baselines were tuned on validation books at a 15\% budget with fixed grids (\cref{app:baselines}).
Their test-set runs were executed before ours and kept unread (each result committed on completion, with timestamps) until our own runs at the same budgets were complete.
At 15\%, our whole-layer allocation lost to RazorAttention and lost all retrieval (\cref{tab:test15}); this outcome led to pausing calibration at the remaining budgets and to the selection-plus-state experiments.
KVzip, CAKE + ResKV and SnapKV + ResKV later joined the same blinded sweep at all six budgets, with no free settings tuned; their results were read only after all of our 0.6B test decisions were final (\cref{tab:budgets}).

\paragraph{6. Selection with a jointly calibrated state (passed).}
CAKE at 15\% with a jointly calibrated state over its evicted tokens, against tuned CAKE: \prelim{+0.31} [\prelim{0.18}, \prelim{0.45}] nats on test, deciding exact match non-inferior.
A second seed reproduced the validation result (\prelim{2.04} vs.\ \prelim{2.03}).
RazorAttention at 15\% with a jointly calibrated state replacing its compensation token, against tuned RazorAttention: \prelim{+1.08} [\prelim{0.86}, \prelim{1.30}] nats on test, deciding exact match \prelim{+0.05} [\prelim{0.01}, \prelim{0.09}].
Before its test evaluation, it passed a pre-registered audit on validation data: no access to future tokens, above full attention on every document, identical scored tokens, and an out-of-domain gain of \prelim{+0.99}.

\paragraph{7. Control without a state (criterion met: the gain is credited to calibration).}
The rule, fixed before the result: if a jointly calibrated, capacity-matched correction from mean statistics, with no state and no more memory, recovers at least half of the state's validation gain over RazorAttention, or comes within 0.10 of its query-shift accuracy, the gain is credited to joint calibration rather than to the state.
It recovered \prelim{98\%} of the gain (\prelim{1.354} vs.\ \prelim{1.340}) and came within \prelim{0.01} on query shift.
This correction is the method we call \method{}.
Its own pre-registered test evaluations against RazorAttention passed at 15\% (\prelim{+1.04} [\prelim{0.83}, \prelim{1.24}]), 25\% (\prelim{+0.35} [\prelim{0.24}, \prelim{0.48}]) and 35\% (\prelim{+0.17} [\prelim{0.09}, \prelim{0.26}]).
It also passed at 50\% (\prelim{+0.073} [\prelim{0.022}, \prelim{0.136}], deciding exact match \prelim{+0.016} [\prelim{0.003}, \prelim{0.028}]).
The evaluations at 25\%, 35\% and 50\% were first run on the wrong device (MPS instead of CPU, unlike every baseline) and re-run on CPU; the CPU runs are canonical, and they reproduced the decisions and the numbers to four decimals at all three budgets.
The affected validation runs were re-run on CPU in the same way; no canonical 0.6B number changed by more than $10^{-4}$.
Three independent calibrations at 15\% give validation key-token NLLs of \prelim{1.354}, \prelim{1.346} and \prelim{1.344} (reported, not deciding).

\paragraph{8. 8B pilot (passed).}
\method{} on RazorAttention against RazorAttention on \mbox{Qwen3-8B-Base}, with the 0.6B protocol, decision rule and calibration recipe, and no re-tuning (RazorAttention's protected fraction fixed at 0.6B's 10\% of query heads).
The specification was registered at 15\%.
One amendment, made before any 8B test result existed: a sanity run showed that the protected heads cover 59 of 288 KV heads (20.5\%), so RazorAttention cannot reach 15\%; all methods moved to 25\%, the lowest feasible budget.
The 8B runs use bf16 weights on a GPU, with the compensation and the attention over kept tokens in fp32, unlike the fp32 CPU runs at 0.6B, and all 8B methods share the device.
A parity check found a small numerical difference, which we accepted before any test result.
Full attention runs the model's native attention.
Every compressed method processes the prompt with the same native attention, then evaluates later positions with our masked attention over the kept tokens in fp32.
With every token kept, this masked path changes the NLL by \prelim{0.0008} nats and agrees with the native path on \prelim{98.3\%} of argmax predictions.
Our result was committed before the competitors' results were read.
Test: \prelim{+0.26} [\prelim{0.20}, \prelim{0.32}] nats; deciding exact match identical on all four deciding tasks (single needle, multi-key, multi-value, multi-turn).
Variable tracking and common-word extraction are not deciding, because full attention does not solve them (exact match \prelim{0.29} and \prelim{0.30}).
Two further calibration seeds, registered in advance and reported without a decision, gave \prelim{+0.288} [\prelim{0.216}, \prelim{0.362}] and \prelim{+0.295} [\prelim{0.222}, \prelim{0.367}], with deciding exact match unchanged or higher.
Both calibrations were interrupted by infrastructure failures, at steps 150 and 125.
Each resumed from its last checkpoint with the same data order and learning-rate schedule but a fresh optimizer state.
Both validation curves are continuous across the resume.

\paragraph{9. Further 8B tests (all passed).}
Registered after the pilot's specification and before any of their results, with the same protocol, recipe, blinding and device, and no re-tuning (CAKE keeps its 0.6B hyperparameters).
\method{} on CAKE at 15\% against CAKE: \prelim{+0.117} [\prelim{0.015}, \prelim{0.210}] nats, deciding exact match \prelim{+0.019} [\prelim{0.006}, \prelim{0.031}]; both criteria hold.
\method{} on RazorAttention against RazorAttention at 35\%: \prelim{+0.099} [\prelim{0.057}, \prelim{0.145}]; at 50\%: \prelim{+0.039} [\prelim{0.005}, \prelim{0.077}]; deciding exact match \prelim{+0.006} [\prelim{0.000}, \prelim{0.016}] at both.
Two further budgets for \method{} on CAKE were registered the same way.
At 10\%: \prelim{+0.212} [\prelim{0.127}, \prelim{0.317}] nats, deciding exact match \prelim{+0.025} [\prelim{0.006}, \prelim{0.047}].
At 5\%: \prelim{+0.221} [\prelim{0.137}, \prelim{0.312}] nats, deciding exact match \prelim{+0.013} [\prelim{0.000}, \prelim{0.028}].
Both calibrations were interrupted by the same infrastructure failure as seed 3, at steps 125 and 100, and resumed in the same way.

\paragraph{10. \method{} on CAKE at 5\% and 10\% on \mbox{Qwen3-0.6B} (passed).}
Below RazorAttention's feasible range, \method{} was calibrated on CAKE with the same recipe and tested against CAKE.
At 5\%: \prelim{+0.261} [\prelim{0.178}, \prelim{0.348}] nats, deciding exact match \prelim{+0.166} [\prelim{0.084}, \prelim{0.244}].
At 10\%: \prelim{+0.324} [\prelim{0.220}, \prelim{0.436}] nats, deciding exact match \prelim{+0.122} [\prelim{0.066}, \prelim{0.181}].
The baselines' test results had been committed days earlier and were read only after ours.
At 15\% (exploratory, not registered; run on 22 December 2026 for \cref{fig:budgets}, with the 15\% calibration of the CAKE control, used until then on validation books only; CAKE's result was known): \prelim{+0.393} [\prelim{0.259}, \prelim{0.545}] nats, deciding exact match \prelim{+0.075} [\prelim{0.022}, \prelim{0.131}], and exact match is equal or higher on all six synthetic tasks.

\paragraph{11. \mbox{Qwen3-8B} at a longer context (registered at 32K, run at 16K; both passed).}
The test was registered at $N=32{,}768$ with $W=2{,}048$: \method{} against RazorAttention at 25\% and against CAKE at 10\%, each calibrated at the test length, with the protocol of tests 8 and 9.
A fallback was fixed at the same time: if 32K did not fit in memory, or the two tests were projected to need more than about 7.5 GPU-hours, both would run at $N=16{,}384$ with $W=1{,}024$, with nothing else changed.
A smoke test on validation data found that 32K fits (49\,GB) but needs about 116\,s per calibration step, so the two tests would need about 17.5 GPU-hours; the fallback was applied before any test result existed.
At 16K: RazorAttention + \method{} \prelim{+0.344} [\prelim{0.254}, \prelim{0.447}] nats, deciding exact match \prelim{+0.013} [\prelim{$-0.003$}, \prelim{0.034}]; CAKE + \method{} \prelim{+0.263} [\prelim{0.154}, \prelim{0.392}], deciding exact match \prelim{+0.013} [\prelim{0.000}, \prelim{0.025}].
Both calibrations were preempted once by the cloud provider and resumed from their last checkpoint as in tests 8 and 9.
Neither had plateaued at 200 steps (validation KL $-2.6\%$ and $-1.14\%$ over the last 25 steps), so both were extended.
The CAKE run plateaued by 300 steps ($-0.46\%$).
The RazorAttention run reached the 300-step cap ($-1.0\%$), and its final parameters were used as the rule requires, although its validation KL at 299 steps (\prelim{0.0306}) was slightly higher than at 199 (\prelim{0.0302}).
Reported, not deciding: the 8K calibrations of tests 8 and 9, used unchanged at 16K, gain \prelim{+0.260} [\prelim{0.155}, \prelim{0.374}] and \prelim{+0.212} [\prelim{0.125}, \prelim{0.313}] over the eviction methods, \prelim{75\%} and \prelim{81\%} of the gains of the 16K calibrations.

\paragraph{12. Query shift on the test set (reported).}
The rule was recorded on 30 November 2026 (before registration 1). The tasks and methods are those of the validation study, on the test seed, at 15\% of the cache, $n=20$, on CPU in fp32.
With no question visible at compression, \method{} on RazorAttention reaches exact match \prelim{0.75}, against \prelim{0.51} for RazorAttention (\prelim{+0.24} [\prelim{0.16}, \prelim{0.31}]) and \prelim{0.24} for KVzip (\prelim{+0.51} [\prelim{0.41}, \prelim{0.61}]).
With the first question visible: \prelim{+0.09} [\prelim{0.03}, \prelim{0.16}] over RazorAttention and \prelim{+0.29} [\prelim{0.21}, \prelim{0.36}] over KVzip.
The recurrent-state variant is indistinguishable from \method{} (\prelim{0.00} [\prelim{$-0.08$}, \prelim{0.06}] with no question visible).

\paragraph{13. \method{} on KVzip, \mbox{Qwen3-0.6B} (passed).}
Registered on OSF (registration 1) before its deciding result existed; the KVzip baseline arm had already been run and seen, and prompted the test.
\method{} was calibrated on KVzip's selection with the standard recipe, at equal memory (KVzip keeps one token per head less).
Test: \prelim{+0.484} [\prelim{0.319}, \prelim{0.680}] nats, deciding exact match \prelim{+0.188} [\prelim{0.147}, \prelim{0.228}].

\paragraph{14. KVzip on \mbox{Qwen3-8B} (passed).}
Registered on OSF (registration 1). KVzip at 15\% and 25\% reported; \method{} on KVzip vs KVzip at 15\%, conditional on test 13 passing, deciding.
The calibration was extended to 300 steps under the plateau rule. Test: \prelim{+0.071} [\prelim{0.038}, \prelim{0.105}] nats; deciding exact match \prelim{+0.006} [\prelim{0.000}, \prelim{0.016}], at the ceiling for both.

\paragraph{15. RULER at 16K tokens (both pairs superior).}
Registered on OSF (registration 1); rule: the RULER average, paired bootstrap over examples within tasks, non-inferior if the lower 95\% bound of the difference exceeds $-2$ points and superior if it exceeds 0.
RazorAttention + \method{} vs RazorAttention at 25\%: \prelim{+1.21} [\prelim{0.77}, \prelim{1.65}]; CAKE + \method{} vs CAKE at 10\%: \prelim{+1.34} [\prelim{0.59}, \prelim{2.07}].
Answers are generated with a real compressed cache (exact prefill, the prompt cache compressed once, decoding over the kept tokens and the generated ones).
Before use, this decoding path was checked against the simulated evaluation used everywhere else: in fp32 it matches to $\le 5\times10^{-7}$ nats on \mbox{Qwen3-0.6B} and $\le 7\times10^{-6}$ on \mbox{Qwen3-8B}, with identical argmax predictions; in bf16, separate prefill and decoding passes change about 2\% of argmax predictions, equally for full attention.
One CAKE + \method{} run hit its time limit after 11 of 13 tasks and was resumed for the remaining two with identical settings.
Disclosure: while verifying the RazorAttention pair, the AI agent session that verifies results and drafts this paper, which is separate from the one that runs the experiments (see the AI disclosure statement), saw the CAKE arm's RULER average before the CAKE + \method{} arm was committed; no per-task numbers were seen, and the CAKE + \method{} calibration and evaluation settings were fixed and running before then.

\paragraph{16. RULER at 8K tokens (registration 2).}
Same rule as test 15. RazorAttention + \method{} vs RazorAttention at 25\%: \prelim{+1.21} [\prelim{0.85}, \prelim{1.60}] (\prelim{91.78} vs.\ \prelim{90.57}; full attention \prelim{94.01}), superior.
CAKE + \method{} vs CAKE at 10\%: \prelim{+1.83} [\prelim{1.08}, \prelim{2.60}] (\prelim{68.88} vs.\ \prelim{67.05}), superior. One run was resumed for its last two tasks with identical settings.

\paragraph{17. Fresh held-out test set, \mbox{Qwen3-8B} (both passed).}
Registered on OSF (registration 2) before it ran: PG-19's official validation split (50 books, never used before; 49 contain key tokens), new synthetic seed 9 with 100 examples per task, the common rule, and the existing calibrations unchanged.
RazorAttention + \method{} vs RazorAttention at 25\%: \prelim{+0.260} [\prelim{0.192}, \prelim{0.333}] nats, deciding exact match \prelim{+0.004} [\prelim{$-0.001$}, \prelim{0.009}].
CAKE + \method{} vs CAKE at 10\%: \prelim{+0.146} [\prelim{0.100}, \prelim{0.195}], deciding exact match \prelim{+0.004} [\prelim{$-0.001$}, \prelim{0.009}].
Our arms were committed before the base arms were run.

\paragraph{18. Second model family: \mbox{Llama-3.1-8B} (both passed).}
Registered on OSF (registration 2) before it ran. Before the test arms, a preparation gate checked one beginning-of-sequence token per example (a tokenization bug that inserted one per text piece for Llama was fixed first; Qwen inputs were verified byte-identical), re-identified RazorAttention's protected heads at the fixed 10\% fraction, and required full-attention needle accuracy of at least 0.75 on validation (it reached 1.0).
RazorAttention + \method{} vs RazorAttention at 25\%: \prelim{+0.277} [\prelim{0.195}, \prelim{0.363}] nats, deciding exact match \prelim{+0.016} [\prelim{0.006}, \prelim{0.028}].
CAKE + \method{} vs CAKE at 10\%: \prelim{+0.178} [\prelim{0.104}, \prelim{0.257}], deciding exact match \prelim{+0.003} [\prelim{$-0.016$}, \prelim{0.019}].
Reported: KVzip has a lower key-token NLL than both pairs (by \prelim{0.38} at 25\% and \prelim{0.92} at 10\%), but at 10\% CAKE + \method{} is \prelim{0.61} higher in deciding exact match.
Our arms were committed before the base arms were read. While diagnosing a stalled job after all arms had finished, the session running the experiments saw log lines with the KVzip score at 10\% and ours before our files were committed; nothing could be changed.

\paragraph{19. RazorAttention at 32K tokens (passed).}
Registered on OSF (registration 1) before its deciding result existed: \method{} against RazorAttention at 25\% on \mbox{Qwen3-8B} at $N=32{,}768$ with $W=2{,}048$, calibrated at that length.
From step 100 the calibration continued on another machine with the same GPU model (RTX PRO 6000), after an 8K test of \mbox{Qwen3-8B} (RazorAttention at 25\%) reproduced its original key-token NLL exactly there.
It plateaued at 200 steps.
Because the GPU changed, the comparator was re-run on the same GPU as our arm; this amendment was fixed before our arm existed, the original comparator stayed unread until our result was committed, and both comparators gave identical results.
RazorAttention + \method{} vs RazorAttention: \prelim{+0.321} [\prelim{0.203}, \prelim{0.445}] nats, deciding exact match \prelim{+0.016} [\prelim{$-0.006$}, \prelim{0.038}]; two of the 20 documents have no key token at this length, so key-token NLL uses 18.
Reported: calibrations from 16K and 8K, used unchanged at 32K, gain \prelim{+0.338} [\prelim{0.240}, \prelim{0.440}] and \prelim{+0.296} [\prelim{0.214}, \prelim{0.382}] over RazorAttention (\prelim{105\%} and \prelim{92\%} of the 32K calibration's gain).

\paragraph{20. Mechanism controls (registrations 2 and 5; reported with a pre-stated reading).}
Rule, as registered: ``A variant that keeps at least 75\% of CalKV's gain means the correction mainly repairs the distribution shift caused by eviction, and the paper will be framed that way. A variant that keeps at most 25\% means the discarded content matters. Anything in between is reported as mixed.''
It is a point-estimate rule; we report the intervals with it.
Validation (registration 2), share of \method{}'s key-token NLL gain over RazorAttention kept, with 95\% intervals.
\mbox{Qwen3-0.6B} at 15\%: another document's statistics \prelim{92\%} [\prelim{88}, \prelim{96}], average statistics of 16 training books \prelim{91\%} [\prelim{86}, \prelim{95}], learned per-head constants \prelim{94\%} [\prelim{89}, \prelim{98}].
\mbox{Qwen3-8B} at 25\%: another document's statistics \prelim{82\%} [\prelim{71}, \prelim{95}], average statistics \prelim{84\%} [\prelim{75}, \prelim{99}], equal-size LoRA adapter without statistics \prelim{109\%} [\prelim{81}, \prelim{142}].
Equal-size LoRA adapter on \mbox{Qwen3-0.6B} (rank 100): \prelim{110\%} [\prelim{97}, \prelim{124}].
A calibration trained with another document's statistics (registration 2's follow-up, triggered by the reading above) keeps \prelim{100\%} [\prelim{96}, \prelim{104}] evaluated with each document's own statistics and \prelim{95\%} [\prelim{90}, \prelim{101}] with shuffled statistics; a contribution network of width 32 keeps \prelim{88\%} [\prelim{84}, \prelim{92}] (reported; the 75\% reading does not apply to it).
Training budget (reported): continued to 600 steps, \method{}'s gain over RazorAttention grows from \prelim{0.92} to \prelim{1.04} nats and the recurrent state's from \prelim{0.93} to \prelim{1.07}; the state is not significantly better at either budget (\prelim{0.01} [\prelim{$-0.05$}, \prelim{0.08}] and \prelim{0.04} [\prelim{$-0.03$}, \prelim{0.10}]).
\method{} without statistics on \mbox{Qwen3-0.6B} (registration 2) was run, but its share, a learned constant per head, did not train away from its initialization, so we do not interpret its result.
Test books on \mbox{Qwen3-8B} (registration 5), RazorAttention at 25\%: another document's statistics \prelim{82\%} [\prelim{73}, \prelim{93}], average statistics \prelim{77\%} [\prelim{68}, \prelim{87}]; CAKE at 10\%: \prelim{82\%} [\prelim{70}, \prelim{96}] and \prelim{87\%} [\prelim{79}, \prelim{98}].
Before any share was computed on the test set, \method{} with its own statistics reproduced the original test results exactly.
Every point estimate meets the 75\% reading; on \mbox{Qwen3-8B} several intervals reach into the range called mixed.
Registration 2 called this reading a repair of ``the distribution shift caused by eviction''. Registration 6's direct measurement on \mbox{Qwen3-0.6B} contradicts a systematic shift (test 24), so we read these shares only as showing that the repair depends little on the discarded content.
The document's own statistics account for \prelim{6}--\prelim{9\%} of the gain on \mbox{Qwen3-0.6B} and \prelim{13}--\prelim{23\%} on \mbox{Qwen3-8B}.

\paragraph{21. Kept versus evicted evidence (registration 5; reported).}
Registered contrast and results in \cref{tab:evidence}: the gain concentrates where evidence was kept on \mbox{Qwen3-0.6B} (for CAKE only just) and does not concentrate on \mbox{Qwen3-8B}; the analysis of where the base methods' damage lies is exploratory (\cref{app:evidence}).

\paragraph{22. \method{} combined with the adapter (registration 5; reported).}
On \mbox{Qwen3-8B} with RazorAttention at 25\% (test books), the equal-size adapter gains \prelim{0.305} [\prelim{0.230}, \prelim{0.381}] nats over RazorAttention, \method{} \prelim{0.256} [\prelim{0.196}, \prelim{0.316}], and the two calibrated together \prelim{0.348} [\prelim{0.270}, \prelim{0.425}].
The combination beats \method{} by \prelim{0.092} [\prelim{0.051}, \prelim{0.138}] and the adapter by \prelim{0.043} [\prelim{0.017}, \prelim{0.069}] (on validation books, by \prelim{0.025} [\prelim{$-0.022$}, \prelim{0.079}]); exact match on the deciding tasks is the same for all.
The combined arm was committed before the others were read.

\paragraph{23. Closest end-to-end competitor: \citet{gatingevict} (registration 3; reported).}
We ran their released \mbox{Qwen3-8B} gate (Hugging Face \texttt{marcusguhao/IndexMem-Qwen3-8B}, SHA-256 \texttt{03df666d\ldots}) and code (commit \texttt{dbcb3d3}, unmodified) in their RULER preset: their post-trained \mbox{Qwen3-8B} with its chat template and thinking off, greedy decoding, a budget of 2,048 entries at 8K tokens (25\%, including 64 compressed slots), 4 sinks and a 128-token window.
Their RULER preset applies the policy by masking over a dense cache during prefill and generation; registration 3 described their protocol loosely as eviction continuing during decoding.
The data were our RULER set at 8K tokens (official generators, seed 42, 13 tasks, 100 examples each), converted to their input format and checked row by row; scoring used the official RULER metric (their own scorer gives identical averages).
Their full attention in their code, run first as a registered sanity check on an RTX PRO 6000, scored \prelim{93.80} (their published \prelim{93.86}); their method needed more shared memory per block than that GPU has and ran on an H100, where a host interruption after 1,148 of 1,300 examples was resumed by generating the remaining 152 with their code (each example is generated independently; the reused rows were reproduced exactly by a partial rerun).
Each method is compared with its own model's full attention: their method scores \prelim{92.99}, a drop of \prelim{0.80} points; RazorAttention + \method{} drops \prelim{2.24} (\prelim{91.78} vs.\ \prelim{94.01}) and RazorAttention alone \prelim{3.45}.
Their published result at 8K and 75\% compression is \prelim{90.14} against \prelim{93.86}, a drop of \prelim{3.72}; on our data their drop is much smaller.
The comparison differs in model (post-trained vs.\ base), prompt format, protocol (their decode-time policy with compressed slots vs.\ our one-shot compression), memory accounting, and GPU (their reference and their method ran on different GPUs).

\paragraph{24. Registration 6 (reported).}
All GPU runs used one RTX PRO 6000 after the environment check (\mbox{Qwen3-8B-Base}, RazorAttention at 25\%, 8K: key-token NLL \prelim{1.3593} reproduced exactly); our arms were committed before any comparator was read.
\emph{Same-model comparison.} On the post-trained \mbox{Qwen3-8B} of test 23, with protected heads re-identified and \method{} calibrated on that model, on the same RULER data in the same token sequence, and in our protocol (the whole prompt, including the question, compressed once), full attention scores \prelim{93.71}; RazorAttention at 25\% \prelim{92.21} (drop \prelim{1.49}), RazorAttention + \method{} \prelim{92.61} (\prelim{1.09}), KVzip \prelim{93.53} (\prelim{0.18}) and KVzip + \method{} \prelim{93.52} (\prelim{0.19}); \citet{gatingevict} drop \prelim{0.80} in their protocol, which compresses only the context (test 23). The RULER result files of this run do not record the GPU, unlike the registration's requirement; the device is recorded with the run's environment check.
\emph{Qwen3-14B.} RazorAttention at 25\%, test books (19 with key tokens): \method{} gains \prelim{0.235} nats [\prelim{0.128}, \prelim{0.358}]; another document's statistics keep \prelim{83\%} [\prelim{66}, \prelim{93}] of the gain (shift repair by the rule), average statistics \prelim{75\%} [\prelim{59}, \prelim{86}] (\prelim{74.8\%}: mixed by the rule); the content share, \prelim{17\%} [\prelim{7}, \prelim{34}], is at most the \mbox{Qwen3-8B} bound of \prelim{27\%}, so by the pre-stated reading it does not grow beyond 8B.
\emph{One calibration at several budgets.} On \mbox{Qwen3-8B} the RazorAttention 25\% calibration, used unchanged, gains \prelim{0.113} [\prelim{0.078}, \prelim{0.150}] nats at 35\% and \prelim{0.050} [\prelim{0.028}, \prelim{0.076}] at 50\%, against \prelim{0.099} and \prelim{0.039} for the calibrations made for those budgets.
On \mbox{Qwen3-0.6B} (test books, CPU), the RazorAttention 15\% calibration used unchanged gains \prelim{0.305} [\prelim{0.213}, \prelim{0.410}], \prelim{0.138} [\prelim{0.088}, \prelim{0.197}] and \prelim{0.060} [\prelim{0.030}, \prelim{0.098}] nats at 25\%, 35\% and 50\%, \prelim{86\%}, \prelim{82\%} and \prelim{82\%} of the gains of the calibrations made for those budgets, and raises deciding exact match by \prelim{0.01}--\prelim{0.04} (all intervals above 0).
\emph{LongBench} (registration 2, Section 7, run under registration 6). Post-trained \mbox{Qwen3-8B}, six English QA datasets (NarrativeQA, Qasper, MultiFieldQA-en, HotpotQA, 2WikiMultihopQA, MuSiQue), first 100 examples each, prompts truncated in the middle to 16,384 tokens, F1. RazorAttention + \method{} vs RazorAttention at 25\%: six-dataset average \prelim{42.14} vs \prelim{41.73} (full attention \prelim{42.55}), difference \prelim{+0.40} [\prelim{$-0.08$}, \prelim{0.95}], non-inferior but not superior. CAKE + \method{} vs CAKE at 10\%: \prelim{42.04} vs \prelim{41.61} (full \prelim{42.65}), \prelim{+0.43} [\prelim{0.15}, \prelim{0.75}], superior. One 2WikiMultihopQA prompt was too short for RazorAttention's minimum window at 25\% after \method{}'s slot; by our rule for infeasible settings it was excluded from both arms of that pair, decided before any comparator ran (all-row averages: \prelim{42.14} vs \prelim{41.84}). A run stopped on that prompt; while diagnosing it, the agent running the experiments saw log lines with our own arms' scores, before any comparator had run. Our completed arm was committed before the comparators were opened.
\emph{Direct measurement of the shift, \mbox{Qwen3-0.6B}} (registration 7's definition; RazorAttention at 15\%, CPU, fp32; penalties chosen on 20 validation books, then 20 test books, each predicted by a map fitted on the other 19; last 1,024 positions; 28 layers). The penalty is interior and the regression beats predicting zero in all 56 layer-conditions. Summed over layers, positions and books, \method{} lowers $\lVert\delta\rVert^2$ from \prelim{$7.16\times10^8$} to \prelim{$5.03\times10^8$} (\prelim{$-30\%$}). The predictable reduction is $R_p=$ \prelim{$1.78\times10^7$} and the book-specific reduction $R_r=$ \prelim{$1.94\times10^8$} (cross term \prelim{$-7.9\times10^4$}), so $S=R_p/(R_p+R_r)=$ \prelim{8.4\%} [\prelim{6.5}, \prelim{11.1}]: by the pre-stated reading (at most 25\%), the measurement contradicts ``calibration mainly repairs a systematic shift''. Under RazorAttention alone, the linear map predicts \prelim{13\%} of $\lVert\delta\rVert^2$; the last layer contributes \prelim{29\%} of it.
\emph{Direct measurement of the shift, \mbox{Qwen3-8B}} (registration 7's definition). The measurement is not interpretable at this size: \method{} does not reduce the summed residual-stream difference from the full model but increases it by \prelim{18\%}, almost all of it in the layers from about the 16th on, where a few channels with very large activations dominate the difference; there the ridge regression also fails to beat predicting zero (it does so in \prelim{40} of 72 layer-conditions, with the penalty interior in all 72), and it predicts only \prelim{5\%} of the difference overall. \method{} is trained on the output distribution, not on hidden states, and lowers the difference only in layers 6--15 and the last two. The registered share is then a ratio of two negative reductions, so we do not read it.

\paragraph{25. Sequential layer-local fitting (registration 2; reported).}
In the six-layer setting of tests 1--3 (\mbox{Qwen3-0.6B}, a bf16 recurrent state, validation), each layer's state was fitted layer by layer as in test 1, but on inputs from the already-compressed earlier layers. Key-token NLL: layer by layer \prelim{1.771}, sequential \prelim{1.741}, joint \prelim{1.424}. Sequential fitting is better than plain layer-local fitting by \prelim{0.030} [\prelim{0.002}, \prelim{0.066}] nats but worse than joint calibration by \prelim{0.316} [\prelim{0.175}, \prelim{0.529}]: it recovers about \prelim{9\%} of the gap, so seeing the shifted inputs is not enough; matching the model's predictions is what matters.

\paragraph{26. Fresh held-out set, \mbox{Qwen3-0.6B} (all four passed).}
Registered in registration 2 (Section 5) before it ran: PG-19's official validation split (books 0--49, 48 with key tokens) and synthetic seed 9 with 100 examples per task, with the existing calibrations unchanged. Deciding tasks by the ceiling and floor rule: single-needle and multi-key retrieval, multi-turn, and key-token NLL. RazorAttention + \method{} vs RazorAttention at 15\%: \prelim{+0.921} [\prelim{0.799}, \prelim{1.051}] nats, deciding exact match \prelim{+0.047} [\prelim{0.033}, \prelim{0.061}]; at 25\%: \prelim{+0.417} [\prelim{0.328}, \prelim{0.513}], \prelim{+0.030} [\prelim{0.019}, \prelim{0.041}]. CAKE + \method{} vs CAKE at 5\%: \prelim{+0.214} [\prelim{0.143}, \prelim{0.291}], \prelim{+0.140} [\prelim{0.103}, \prelim{0.180}]; at 10\%: \prelim{+0.254} [\prelim{0.175}, \prelim{0.341}], \prelim{+0.121} [\prelim{0.088}, \prelim{0.155}]. Our arms were committed before any baseline ran.

\paragraph{27. Questions after compression: KVzip + \method{} and the fresh held-out set (reported).}
Registration 4 added KVzip + \method{} at 15\% on the query-shift tasks. On the test set (20 examples per task), with no question visible at compression, it answers \prelim{0.90} against \prelim{0.24} for KVzip (gain \prelim{0.66} [\prelim{0.55}, \prelim{0.78}]) and \prelim{0.75} for RazorAttention + \method{} (\prelim{0.15} [\prelim{0.06}, \prelim{0.24}]); with the first question visible, \prelim{0.94} against \prelim{0.46} and \prelim{0.75}. On the fresh held-out set of test 26 (100 examples per task), RazorAttention + \method{} answers \prelim{0.80} with no question visible against \prelim{0.44} for RazorAttention (\prelim{0.36} [\prelim{0.31}, \prelim{0.41}]), and KVzip + \method{} \prelim{0.92} (\prelim{0.12} [\prelim{0.09}, \prelim{0.16}] above RazorAttention + \method{}), against \prelim{0.27} for KVzip (gain \prelim{0.65} [\prelim{0.60}, \prelim{0.70}]); with the first question visible, KVzip + \method{} answers \prelim{0.95} against \prelim{0.58} for KVzip (\prelim{0.38} [\prelim{0.33}, \prelim{0.42}]), and on multi-turn retrieval \prelim{0.94} against \prelim{0.60} (\prelim{0.34} [\prelim{0.30}, \prelim{0.39}]), almost all of it after the first turn. Our arms were committed before each contrast.

\paragraph{28. \mbox{Llama-3.2-1B} (both passed).}
Registered in registration 2 (Section 6): RazorAttention + \method{} vs RazorAttention at 25\% and CAKE + \method{} vs CAKE at 10\%, with protected heads identified on the model and the standard recipe. The calibrations ran on a rented GPU because training on the Mac exhausted its memory; all seven evaluation arms ran on the same Mac GPU in fp32, ours committed first. RazorAttention: \prelim{+0.349} [\prelim{0.267}, \prelim{0.434}] nats, deciding exact match \prelim{+0.004} [\prelim{0.000}, \prelim{0.013}]. CAKE: \prelim{+0.176} [\prelim{0.095}, \prelim{0.250}], \prelim{+0.013} [\prelim{$-0.013$}, \prelim{0.050}].

\paragraph{29. LESS, layer by layer against joint (registrations 2 and 8; reported).}
LESS~\citep{less}, reimplemented as in \cref{app:baselines}, on RazorAttention at 15\% (\mbox{Qwen3-0.6B}), fitted layer by layer as published or calibrated jointly with our KL objective.
The first joint run did not train: its validation KL moved from \prelim{0.1054} to \prelim{0.1034}, above RazorAttention's \prelim{0.0888}, because LESS's small initialization and our short schedule left most parameters at their initial values.
Registration 8 gave the joint arm the layer-local arm's schedule (learning rate $10^{-3}$ halved every 640 steps, 2,560 steps), before any result of the retrained arm existed; the retrained run passed its registered early stop at step 200 (\prelim{$-17\%$}) and ended at \prelim{0.0673} (\prelim{$-36\%$}).
Key-token NLL gain over RazorAttention, with 95\% intervals: on validation (18 books), layer by layer \prelim{0.54}, joint \prelim{0.82} [\prelim{0.59}, \prelim{1.08}], \method{} \prelim{0.92}; joint minus layer by layer \prelim{$-0.28$} [\prelim{$-0.41$}, \prelim{$-0.16$}], joint minus \method{} \prelim{+0.09} [\prelim{0.01}, \prelim{0.19}].
On the fresh held-out set of test 26 (48 books), layer by layer \prelim{0.53} [\prelim{0.43}, \prelim{0.64}], joint \prelim{0.87} [\prelim{0.76}, \prelim{1.00}], \method{} \prelim{0.92} [\prelim{0.80}, \prelim{1.06}]; joint minus layer by layer \prelim{$-0.34$} [\prelim{$-0.43$}, \prelim{$-0.26$}], joint minus \method{} \prelim{+0.05} [\prelim{$-0.01$}, \prelim{0.11}].
Exact match on the held-out synthetic tasks (100 per task; RazorAttention / \method{} / layer by layer / joint): multi-value \prelim{0.55} / \prelim{0.62} / \prelim{0.63} / \prelim{0.61}, variable tracking \prelim{0.08} / \prelim{0.12} / \prelim{0.09} / \prelim{0.12}, multi-turn \prelim{0.68} / \prelim{0.81} / \prelim{0.83} / \prelim{0.78}; single-needle and multi-key retrieval are at \prelim{0.93}--\prelim{1.00} for all.
In exploratory contrasts, the layer-by-layer fit is ahead of the joint one on multi-turn (\prelim{0.06}, CI [\prelim{0.03}, \prelim{0.09}]) and behind it on variable tracking (\prelim{0.03} [\prelim{0.01}, \prelim{0.06}]).

\paragraph{30. KVzip on the fresh held-out set (registration 2; reported, means only).}
Registration 2 (Section 5) also ran KVzip at each budget of test 26, reported without a contrast. The method \method{} is added to is CAKE at 5\% and 10\% and RazorAttention at 15\% and 25\%, as in test 26.
Key-token NLL (48 books), KVzip / \method{} on the base method / the base method / StreamingLLM: 5\%: \prelim{3.18} / \prelim{3.65} / \prelim{3.86} / \prelim{4.80}; 10\%: \prelim{1.63} / \prelim{3.04} / \prelim{3.30} / \prelim{3.95}; 15\%: \prelim{1.28} / \prelim{1.60} / \prelim{2.52} / \prelim{3.47}; 25\%: \prelim{1.03} / \prelim{1.27} / \prelim{1.68} / \prelim{2.78}; full attention \prelim{0.70}.
Mean exact match over the six synthetic tasks (100 per task), in the same order: 5\%: \prelim{0.04} / \prelim{0.19} / \prelim{0.11} / \prelim{0.00}; 10\%: \prelim{0.41} / \prelim{0.35} / \prelim{0.26} / \prelim{0.03}; 15\%: \prelim{0.54} / \prelim{0.59} / \prelim{0.55} / \prelim{0.06}; 25\%: \prelim{0.63} / \prelim{0.61} / \prelim{0.57} / \prelim{0.14}; full attention \prelim{0.70}.
As on the test set (\cref{tab:budgets}), KVzip has the lowest key-token NLL of all compressed methods at every budget.
At 5\%, its retrieval collapses: single-needle and multi-key exact match are \prelim{0.06}, against \prelim{0.99} and \prelim{0.94} at 15\% (on the test set, \prelim{0.05} at 5\%).
KVzip allocates one top-$k$ over all heads and protects no initial or recent tokens (\cref{app:baselines}), but the lost initial tokens are not the cause: the version matched to the official code (test 31), which never evicts the first 4 tokens, scores \prelim{0.00} on both tasks at 5\% on the test set (20 examples each). We have not tested the other two features as causes.

\paragraph{31. KVzip matched to the official code (registration 9; passed in every tested setting).}
Our KVzip reimplementation (\cref{app:baselines}) differs from the official code mainly in that it protects no initial tokens, while the official code never evicts its system prompt and includes it when scoring; it also uses slightly different repeat prompts and chunks of 2,048 instead of 2,000 tokens.
The ninth registration matches these (on a base model, the first 4 tokens take the system prompt's place and count against the budget) and tests \method{} on the matched version wherever it falls short of full attention by at least \prelim{0.30} nats of key-token NLL or \prelim{0.10} in pooled multi-turn exact match, judged from the KVzip baseline alone.
Its key-token NLL at 5, 10, 15 and 25\% is \prelim{2.655}, \prelim{1.667}, \prelim{1.315} and \prelim{0.997} (full attention \prelim{0.703}), so 5--15\% qualify on key-token NLL and 25\% (\prelim{+0.294}) does not.
Calibrated with the standard recipe, \method{} passes at all three budgets: key-token NLL gain \prelim{+1.013} [\prelim{0.853}, \prelim{1.182}] at 5\%, \prelim{+0.647} [\prelim{0.456}, \prelim{0.852}] at 10\% and \prelim{+0.479} [\prelim{0.320}, \prelim{0.661}] at 15\% (\prelim{52}\%, \prelim{67}\% and \prelim{78}\% of KVzip's gap to full attention); deciding exact match \prelim{+0.294} [\prelim{0.228}, \prelim{0.366}], \prelim{+0.231} [\prelim{0.178}, \prelim{0.288}] and \prelim{+0.122} [\prelim{0.088}, \prelim{0.159}].
At 15\%, the gain equals test 13's with our earlier version (\prelim{+0.484}).
Reported only, at 25\% (calibrated because the multi-turn tasks qualify there): \method{} lowers KVzip's key-token NLL from \prelim{0.997} to \prelim{0.736} (\prelim{+0.261} [\prelim{0.170}, \prelim{0.358}], \prelim{89\%} of the gap); exact match rises on multi-value retrieval (\prelim{+0.10}) and multi-turn (\prelim{+0.15}), falls on variable tracking (\prelim{$-0.06$}) and is unchanged on the other three tasks.
On the pooled multi-turn tasks (100 examples each; full attention \prelim{0.975}), the matched KVzip falls short at all four budgets (\prelim{0.141}, \prelim{0.454}, \prelim{0.565} and \prelim{0.690} at 5, 10, 15 and 25\%), so each is also tested there; 25\% is tested only there.
\method{} passes at all four: it raises pooled exact match from \prelim{0.141} to \prelim{0.773} at 5\% (\prelim{+0.633} [\prelim{0.602}, \prelim{0.663}]), from \prelim{0.454} to \prelim{0.910} at 10\% (\prelim{+0.456} [\prelim{0.423}, \prelim{0.488}]), from \prelim{0.565} to \prelim{0.926} at 15\% (\prelim{+0.361} [\prelim{0.333}, \prelim{0.390}]) and from \prelim{0.690} to \prelim{0.944} at 25\% (\prelim{+0.254} [\prelim{0.229}, \prelim{0.280}]); when no question is visible at compression, it rises from \prelim{0.15} to \prelim{0.79}, from \prelim{0.28} to \prelim{0.89}, from \prelim{0.41} to \prelim{0.91} and from \prelim{0.58} to \prelim{0.94}.
On \mbox{Qwen3-8B}, the matched KVzip qualifies on key-token NLL at 5\% and 10\% (\prelim{2.817} and \prelim{1.271}; full attention \prelim{0.684}), on multi-turn exact match at 5\% (\prelim{0.791}; full \prelim{0.999}) and on RULER at 8K tokens at 10\% (\prelim{84.39}; full \prelim{94.01}); at 15\% and 25\% it is within \prelim{0.28} nats and \prelim{0.004} exact match of full attention, so 15\% is reported only and 25\% is not calibrated.
\method{} passes in all four settings: key-token NLL \prelim{+0.617} [\prelim{0.480}, \prelim{0.760}] at 5\% and \prelim{+0.261} [\prelim{0.184}, \prelim{0.347}] at 10\% (\prelim{29\%} and \prelim{45\%} of the gap; deciding exact match \prelim{$-0.006$} [\prelim{$-0.066$}, \prelim{0.050}] and \prelim{+0.013} [\prelim{$-0.006$}, \prelim{0.031}]); pooled multi-turn exact match at 5\% from \prelim{0.791} to \prelim{0.918} (\prelim{+0.128} [\prelim{0.106}, \prelim{0.150}]); and RULER at 10\% from \prelim{84.39} to \prelim{86.68} (\prelim{+2.29} [\prelim{1.72}, \prelim{2.88}], superior).
At 5\%, single-needle and multi-key exact match fall from \prelim{0.85} to \prelim{0.80} and from \prelim{0.80} to \prelim{0.65}, and multi-value rises from \prelim{0.28} to \prelim{0.44}.
Both registered predictions hold: the key-token NLL gain is larger at 5\% than at 10\% (paired difference \prelim{0.355} [\prelim{0.192}, \prelim{0.515}]), and \method{} passes in every qualifying multi-turn setting.
Reported only: at 15\%, \method{} gains \prelim{0.079} [\prelim{0.045}, \prelim{0.115}] nats (\prelim{0.071} with our earlier version, test 14); multi-turn exact match at 10\% and 15\% is near its ceiling (gains \prelim{0.028} and \prelim{0.003}).
Decoding time (Section 8 of the registration; \cref{app:speed}): at 10\% and 16K tokens, \method{} adds \prelim{8.8}\,ms per step to KVzip at batch size 1 and \prelim{4.4}\,ms (\prelim{3.6\%}) at batch size 32.

\paragraph{32. The adapter at other budgets (registration 9; reported, with a prediction).}
The equal-size LoRA adapter of test 20 (\mbox{Qwen3-0.6B}, rank 100, calibrated with RazorAttention at 15\%) was evaluated unchanged with RazorAttention at 25, 35 and 50\% on the test books, and compared with RazorAttention, with \method{} calibrated at 15\% and used unchanged (test 24), and with \method{} calibrated at each target budget.
Key-token NLL, adapter / \method{} from 15\% / \method{} at the target budget / RazorAttention: 25\%: \prelim{0.982} / \prelim{1.182} / \prelim{1.133} / \prelim{1.487}; 35\%: \prelim{0.816} / \prelim{0.961} / \prelim{0.931} / \prelim{1.100}; 50\%: \prelim{0.723} / \prelim{0.826} / \prelim{0.813} / \prelim{0.886}.
The adapter gains \prelim{0.505} [\prelim{0.379}, \prelim{0.645}], \prelim{0.283} [\prelim{0.178}, \prelim{0.401}] and \prelim{0.163} [\prelim{0.083}, \prelim{0.255}] nats over RazorAttention, \prelim{143\%} [\prelim{129}, \prelim{164}], \prelim{168\%} [\prelim{140}, \prelim{222}] and \prelim{223\%} [\prelim{159}, \prelim{467}] of the gain of \method{} calibrated at the target budget; \method{} from 15\% keeps \prelim{86\%} [\prelim{81}, \prelim{92}], \prelim{82\%} [\prelim{73}, \prelim{102}] and \prelim{82\%} [\prelim{68}, \prelim{144}].
The adapter's key-token NLL is lower than that of \method{} from 15\% by \prelim{0.200} [\prelim{0.147}, \prelim{0.253}], \prelim{0.145} [\prelim{0.083}, \prelim{0.211}] and \prelim{0.103} [\prelim{0.048}, \prelim{0.162}] nats.
On the synthetic tasks (20 examples each), the adapter has the highest multi-turn exact match of the four arms at all three budgets and the lowest variable-tracking exact match at 35\% and 50\% (\prelim{0.11} and \prelim{0.28}, against \prelim{0.16}--\prelim{0.19} and \prelim{0.41}--\prelim{0.44}).
On \mbox{Qwen3-8B}, the rank-41 adapter of test 20 (calibrated at 25\%) was compared in the same way at 35\% and 50\%, with \method{} from 25\% (test 24).
Key-token NLL, in the same order: 35\%: \prelim{0.800} / \prelim{0.897} / \prelim{0.911} / \prelim{1.010}; 50\%: \prelim{0.726} / \prelim{0.799} / \prelim{0.809} / \prelim{0.848}.
Of the gain of \method{} calibrated at the target budget, the adapter keeps \prelim{212\%} [\prelim{161}, \prelim{313}] and \prelim{313\%} [\prelim{184}, \prelim{1214}], and \method{} from 25\% \prelim{114\%} [\prelim{92}, \prelim{162}] and \prelim{127\%} [\prelim{74}, \prelim{472}]; the adapter's key-token NLL is lower than that of \method{} from 25\% by \prelim{0.097} [\prelim{0.065}, \prelim{0.131}] and \prelim{0.073} [\prelim{0.047}, \prelim{0.101}] nats, and exact match differs by at most \prelim{0.06} between the four arms.
The registered prediction, that \method{} from the source budget keeps a larger share than the adapter at every target budget, was not borne out on either model.

\paragraph{33. Where in depth the correction acts (registration 9; reported).}
On \mbox{Qwen3-0.6B}, \method{} calibrated with RazorAttention at 15\% was used unchanged in one third of the layers only (0--9, 10--18 or 19--27) or in all but one third, with the other layers running RazorAttention exactly as in its own arm (test books and the six synthetic tasks).
Share of the all-layer key-token NLL gain (\prelim{1.037} nats) kept, with 95\% intervals: one third alone: 0--9 \prelim{58\%} [\prelim{50}, \prelim{65}], 10--18 \prelim{38\%} [\prelim{30}, \prelim{46}], 19--27 \prelim{7\%} [\prelim{6}, \prelim{9}]; all but one third: without 0--9 \prelim{45\%} [\prelim{36}, \prelim{54}], without 10--18 \prelim{65\%} [\prelim{59}, \prelim{71}], without 19--27 \prelim{93\%} [\prelim{91}, \prelim{95}].
By the registered description rule (a third is sufficient if it alone keeps at least 50\%, necessary if removing it loses at least 50\%), the first third is sufficient and necessary and the other two are neither; the shares of the three thirds add up to \prelim{103\%}.
Deciding exact match (all layers: \prelim{+0.056} over RazorAttention) rises by \prelim{0.075} [\prelim{0.041}, \prelim{0.113}] with \method{} in layers 0--9, alone or together with 19--27, and changes by \prelim{$-0.003$} to \prelim{+0.044} in the other arms (all intervals include 0).
On \mbox{Qwen3-8B} (RazorAttention at 25\%, thirds 0--11, 12--23 and 24--35; all-layer gain \prelim{0.256} nats), one third alone keeps \prelim{23\%} [\prelim{10}, \prelim{36}], \prelim{66\%} [\prelim{55}, \prelim{76}] and \prelim{19\%} [\prelim{14}, \prelim{24}], and all but one third \prelim{85\%} [\prelim{76}, \prelim{93}] without 0--11, \prelim{40\%} [\prelim{27}, \prelim{53}] without 12--23 and \prelim{84\%} [\prelim{76}, \prelim{91}] without 24--35: the middle third is sufficient and necessary and the other two are neither; the three thirds add up to \prelim{108\%}.
Deciding exact match is \prelim{0.972} with RazorAttention and with \method{} in all layers, and within \prelim{0.01} of it in every arm.
As registered, the parameters were calibrated with all layers active, so these arms show where the jointly calibrated correction acts on the output, not where information about the discarded tokens is stored.

\paragraph{34. The stacked model with other documents' statistics (registration 9; reported, with a pre-stated reading).}
The stacked calibration of test 22 (\method{} and a rank-41 adapter trained jointly; \mbox{Qwen3-8B}, RazorAttention at 25\%, test books) was evaluated with each document's own statistics, which reproduces test 22 exactly (key-token NLL \prelim{1.011}), with another test document's statistics (\prelim{1.047}) and with the average statistics of 16 training books (\prelim{1.049}); the adapter alone has \prelim{1.054}.
Of the own-statistics gain over the adapter alone (\prelim{0.043} [\prelim{0.017}, \prelim{0.069}] nats, test 22), another document's statistics keep \prelim{17\%} [\prelim{$-80$}, \prelim{64}] and average statistics \prelim{13\%} [\prelim{$-64$}, \prelim{51}]; own statistics beat another document's by \prelim{0.036} [\prelim{0.015}, \prelim{0.058}] nats.
By the pre-stated reading (at most 25\%), the stacked model's gain over the adapter depends on the document's own statistics, as predicted; the intervals of the shares are wide because that gain is small.
Exact match on the synthetic tasks differs by at most \prelim{0.04} between the three.

\paragraph{Registered tests.}
All registered tests are reported above, with their results, except the two equal-memory comparisons of the second registration (with Attention Matching and SnapKV + VECTOR), which were not run.
An exploratory analysis that was not registered, the oracle decomposition of \cref{app:oracle}, ran on 23 December 2026, after all registered tests; it evaluates fixed calibrations and changes no decision.

\paragraph{Exploratory analysis (pre-registered on validation, not deciding).}
\begin{itemize}[leftmargin=*,itemsep=1pt,topsep=2pt]
  \item \emph{Joint calibration of ResKV (pre-registered validation exploration).} On CAKE at 15\%, a learned correction of ResKV's centroids (a per-head logit bias and value map) gives key-token NLL \prelim{2.182} when fitted layer by layer, the same as training-free ResKV (\prelim{2.182}), and \prelim{2.012} when trained jointly; \method{} on CAKE reaches \prelim{1.966}. Multi-turn exact match is \prelim{0.54} for all three. The joint run crashed once (a near-tie in CAKE's selection was recomputed differently on MPS; fixed by caching the selection) and resumed from step 25.
\end{itemize}

\section{Additional results}
\label{app:results}

\paragraph{What joint calibration repairs: summary.}
\Cref{tab:explanations} collects the explanations of \method{}'s gain that our controls test, and \cref{tab:depth} shows where in the network the hidden-state error falls on \mbox{Qwen3-0.6B}.

\begin{table}[h]
\centering
\small
\caption{Explanations of what joint calibration repairs, and the evidence for each. ``Consistent with'': what remains once the others are ruled out; one registered prediction of it held (test 34).}
\label{tab:explanations}
\begin{tabular}{@{}p{0.26\linewidth}p{0.50\linewidth}p{0.18\linewidth}@{}}
\toprule
\raggedright Explanation & \raggedright Evidence & \raggedright Verdict \tabularnewline
\midrule
\raggedright Better estimates of the discarded tokens' share and contribution & \raggedright Corrections fitted layer by layer reproduce each layer's attention output but give no gain (\cref{sec:exp-joint}); the training-free estimates are far off (\cref{sec:keep-or-summarize}); the exact share or contribution alone closes only \prelim{28\%} or \prelim{14\%} of the gap, and \method{}'s contribution is not an estimate of the exact one (exploratory, \cref{app:oracle}) & \raggedright ruled out \tabularnewline
\raggedright A memory of the discarded content & \raggedright Another document's statistics keep \prelim{82}--\prelim{92\%} of the gain, average statistics \prelim{75}--\prelim{91\%}, and a recurrent state storing 65 times more does no better (\cref{sec:exp-mech,sec:exp-state}); the document's own statistics add \prelim{8}--\prelim{18\%} & \raggedright mostly ruled out \tabularnewline
\raggedright A fixed shift of the hidden states & \raggedright Only \prelim{8\%} (CI [\prelim{6}, \prelim{11}]) of the reduction in hidden-state error is linearly predictable from the full model's hidden states (\mbox{Qwen3-0.6B}; not interpretable on \mbox{Qwen3-8B}; test 24) & \raggedright ruled out for linear maps on \mbox{Qwen3-0.6B} \tabularnewline
\raggedright A correction specific to each document, mostly learnable without the statistics & \raggedright An adapter that sees no statistics matches \method{}; added to it, \method{} gains about the statistics-dependent part (\cref{sec:exp-state}, test 22), and that further gain needs the document's own statistics (registered, test 34) & \raggedright consistent with \tabularnewline
\bottomrule
\end{tabular}
\end{table}

\begin{table}[h]
\centering
\small
\caption{\mbox{Qwen3-0.6B}, RazorAttention at 15\%, test books: change in the squared difference between the compressed and the full model's hidden states after each layer when \method{} is added (summed over 20 books and the last 1,024 positions; test 24). This pattern is specific to \mbox{Qwen3-0.6B}: on \mbox{Qwen3-8B}, \method{} increases the summed difference by \prelim{18\%}, mostly from about the 16th layer on, where a few channels with very large activations dominate it (test 24).}
\label{tab:depth}
\begin{tabular}{@{}lccccccc@{}}
\toprule
Layers & 0--3 & 4--7 & 8--11 & 12--15 & 16--19 & 20--23 & 24--27 \\
\midrule
Change & \prelim{$-4\%$} & \prelim{$-10\%$} & \prelim{$-14\%$} & \prelim{$-19\%$} & \prelim{$-19\%$} & \prelim{$-29\%$} & \prelim{$-31\%$} \\
\bottomrule
\end{tabular}
\end{table}

\paragraph{Oracle decomposition (exploratory).}
\label{app:oracle}
This analysis was not registered: it ran on 23 December 2026, after all registered tests, and evaluates fixed calibrations on the test books.
By \cref{prop:decomp}, the output at a decoding position mixes the kept tokens' output $\oX$ with the discarded tokens' contribution $\oE$, weighted by their share, and a compensation must estimate both.
RazorAttention's token uses the first-order estimates and \method{} corrects them; in simulation the discarded tokens are still available, so either estimate can be replaced by its exact value (an oracle, which no deployed method could use).
\Cref{tab:oracle} combines the estimates on \mbox{Qwen3-0.6B} with RazorAttention at 15\%, all on \method{}'s kept set, which has one token per head fewer than RazorAttention's (key-token NLL \prelim{2.615} instead of \prelim{2.613} with the first-order estimates).
Three combinations reproduce known results to within $2\times10^{-6}$ nats: the first-order estimates on RazorAttention's own kept set, the exact ones (full attention) and \method{}'s.
The exact contribution alone closes \prelim{14\%} of the gap to full attention and the exact share alone \prelim{28\%}: the two errors interact, and only together do they account for the damage.
\method{}, which sees only each head's count, mean key and mean value, closes \prelim{54\%}; its key-token NLL is lower than with the exact contribution and the first-order share by \prelim{0.76} nats (CI [\prelim{0.62}, \prelim{0.91}]; all 20 books), and than with the exact share and the mean value by \prelim{0.51} (CI [\prelim{0.36}, \prelim{0.65}]; 19 of 20).
With \method{}'s share, the exact contribution in place of \method{}'s raises key-token NLL by \prelim{0.69} (CI [\prelim{0.54}, \prelim{0.83}]; all 20 books); with \method{}'s contribution, the exact share in place of \method{}'s changes it by \prelim{$-0.09$} (CI [\prelim{$-0.35$}, \prelim{0.17}]) but raises the NLL over all tokens by \prelim{0.31} (CI [\prelim{0.27}, \prelim{0.34}]; all 20 books).
This is consistent with \method{}'s contribution absorbing the error of its share, as \cref{eq:absorb} allows, rather than estimating the discarded tokens' contribution; with an inexact share the exact contribution is not the one that makes the output exact, so this is partly expected.
Paired with the exact contribution, \method{}'s share is only \prelim{0.08} nats better than the first-order one (CI [\prelim{0.06}, \prelim{0.10}]), in line with the share correction $f$ carrying little of the gain (\cref{sec:exp-mech}).
The analysis does not show that \method{} ignores the discarded content, which the statistics controls of \cref{sec:exp-mech} test, and it covers one model, eviction method and budget.

\begin{table}[h]
\centering
\small
\caption{Oracle decomposition (exploratory, not registered; \cref{app:oracle}): \mbox{Qwen3-0.6B}, RazorAttention at 15\%, 20 test books, all on \method{}'s kept set. Each cell pairs a share estimate (row) with a contribution estimate (column): first-order (RazorAttention's compensation token), exact (computed from the discarded tokens) or \method{}'s. Key-token NLL, with the share of the gap from the first-order estimates to full attention that is closed, and NLL over all continuation tokens.}
\label{tab:oracle}
\begin{tabular}{@{}lccc@{}}
\toprule
& \multicolumn{3}{c}{Contribution: key-token NLL (gap closed) / all tokens} \\
\cmidrule(l){2-4}
Share & mean value $\bar v$ & exact $\oE$ & \method{}'s \\
\midrule
first-order & \prelim{2.62} (0\%) / \prelim{2.88} & \prelim{2.34} (\prelim{14\%}) / \prelim{2.86} & -- \\
exact & \prelim{2.09} (\prelim{28\%}) / \prelim{2.94} & \prelim{0.70} (100\%) / \prelim{2.77} & \prelim{1.49} (\prelim{59\%}) / \prelim{3.14} \\
\method{}'s & -- & \prelim{2.26} (\prelim{18\%}) / \prelim{2.85} & \prelim{1.58} (\prelim{54\%}) / \prelim{2.84} \\
\bottomrule
\end{tabular}
\end{table}

\paragraph{Robustness of the \mbox{Qwen3-0.6B} result.}
On CAKE at 15\% (validation books), \method{} does at least as well as the jointly calibrated state (\prelim{1.97} vs.\ \prelim{2.03}; CAKE alone \prelim{2.25}).
The evaluation passed an audit before any test run (\cref{app:record}, test 6); the gain holds on WikiText-2 (\prelim{1.03} nats, CI [\prelim{0.85}, \prelim{1.26}]) and across three calibration seeds (validation \prelim{1.354}, \prelim{1.346}, \prelim{1.344}; RazorAttention \prelim{2.27}).
Standard evaluations also flatter query-aware methods: moving SnapKV's scoring queries 512 tokens earlier, away from the question, costs it \prelim{0.36} nats of key-token NLL on validation books.

\paragraph{Kept versus evicted evidence.}
\label{app:evidence}
This analysis was registered before it ran (OSF registration 5, Section 3) and is reported, not deciding.
For each key token $t$, $m_t$ is the share of the full model's attention, at the position that predicts $t$ and summed over all layers and query heads, that falls on prompt positions kept by the corresponding KV head (the 4 sinks excluded; positions a method always keeps count as kept).
It depends only on the full model and the keep mask.
Key tokens are split into terciles of $m_t$ (ties go to the upper tercile), and the gain of \method{} is averaged in each (\cref{tab:evidence}).
By the rule fixed in advance, the gain concentrates where evidence was kept on \mbox{Qwen3-0.6B} (for CAKE only just: the interval's lower bound is \prelim{0.001}), and does not concentrate on \mbox{Qwen3-8B}; it never concentrates where evidence was evicted, as restoring lost content would predict.
On average, CAKE keeps a larger share of the full model's attention than RazorAttention on \mbox{Qwen3-8B} (\prelim{0.51} vs.\ \prelim{0.39}), despite its smaller budget.

\emph{Exploratory, not registered:} the base method's loss by tercile shows where the damage lies.
CAKE's key-token NLL is much higher on tokens whose evidence it evicted (bottom vs.\ top tercile: \prelim{3.80} vs.\ \prelim{1.63} on \mbox{Qwen3-8B}, \prelim{4.20} vs.\ \prelim{2.60} on \mbox{Qwen3-0.6B}), and \method{} recovers only \prelim{5\%} and \prelim{4\%} of that loss there, against \prelim{15\%} and \prelim{18\%} in the top tercile.
RazorAttention's loss varies much less across terciles (\prelim{1.50} vs.\ \prelim{1.13} on \mbox{Qwen3-8B}), and \method{} recovers \prelim{17}--\prelim{26\%} of it in every tercile on \mbox{Qwen3-8B}.
This is consistent with the small gains on CAKE: its damage falls mostly on tokens whose evidence it evicted, which a correction of the remaining computation cannot restore.

\begin{table}[h]
\centering
\small
\caption{Gain of \method{} in key-token NLL by tercile of the kept evidence share $m_t$ (test books; 95\% document-bootstrap intervals). Bottom: evidence mostly evicted; top: mostly kept.}
\label{tab:evidence}
\begin{tabular}{@{}lcccccc@{}}
\toprule
Setting & Key tokens & Mean $m_t$ & Bottom & Middle & Top & Top $-$ bottom \\
\midrule
\mbox{Qwen3-8B}, RazorAttention 25\% & 221 & \prelim{0.39} & \prelim{0.33} & \prelim{0.30} & \prelim{0.19} & \prelim{$-0.13$} [\prelim{$-0.25$}, \prelim{0.03}] \\
\mbox{Qwen3-8B}, CAKE 10\% & 221 & \prelim{0.51} & \prelim{0.18} & \prelim{0.25} & \prelim{0.24} & \prelim{0.06} [\prelim{$-0.18$}, \prelim{0.26}] \\
\mbox{Qwen3-0.6B}, RazorAttention 15\% & 289 & \prelim{0.31} & \prelim{0.92} & \prelim{1.45} & \prelim{1.36} & \prelim{0.44} [\prelim{0.03}, \prelim{0.81}] \\
\mbox{Qwen3-0.6B}, CAKE 10\% & 289 & \prelim{0.30} & \prelim{0.16} & \prelim{0.34} & \prelim{0.46} & \prelim{0.30} [\prelim{0.001}, \prelim{0.60}] \\
\bottomrule
\end{tabular}
\end{table}

\Cref{tab:worth-full} gives the six-layer study of \cref{sec:exp-joint}, including window extensions combined with a state: at equal memory, a slightly longer window plus a state also beats a longer window alone (last two rows).
\begin{table}[t]
\centering
\small
\caption{RULER at 16K tokens on \mbox{Qwen3-8B-Base}, per task (100 examples each); \cref{tab:ruler8k-full} gives 8K. The cache budget is 25\% for RazorAttention and 10\% for CAKE; the kept cache never exceeded the budget. Bold: the better of each pair (with or without \method{}).}
\label{tab:ruler-full}
\begin{tabular}{@{}lccccc@{}}
\toprule
Task & Full & Razor + \method{} & Razor & CAKE + \method{} & CAKE \\
\midrule
NIAH single 1 & \prelim{100} & \prelim{100} & \prelim{100} & \prelim{100} & \prelim{100} \\
NIAH single 2 & \prelim{100} & \prelim{100} & \prelim{100} & \prelim{99} & \best{\prelim{100}} \\
NIAH single 3 & \prelim{100} & \prelim{100} & \prelim{100} & \prelim{10} & \best{\prelim{12}} \\
NIAH multi-key 1 & \prelim{98} & \prelim{98} & \prelim{98} & \prelim{98} & \prelim{98} \\
NIAH multi-key 2 & \prelim{97} & \prelim{96} & \prelim{96} & \best{\prelim{52}} & \prelim{49} \\
NIAH multi-key 3 & \prelim{100} & \prelim{100} & \prelim{100} & \best{\prelim{14}} & \prelim{12} \\
NIAH multi-value & \prelim{99.3} & \best{\prelim{80.5}} & \prelim{74.3} & \best{\prelim{84.8}} & \prelim{84.3} \\
NIAH multi-query & \prelim{97} & \best{\prelim{96}} & \prelim{95.3} & \best{\prelim{95}} & \prelim{93.5} \\
Variable tracking & \prelim{100} & \best{\prelim{92.4}} & \prelim{85} & \prelim{100} & \prelim{100} \\
Common words & \prelim{90} & \best{\prelim{78.3}} & \prelim{75.7} & \best{\prelim{67.4}} & \prelim{56.3} \\
Frequent words & \prelim{94.7} & \prelim{91.3} & \best{\prelim{92.7}} & \best{\prelim{68}} & \prelim{67.7} \\
QA 1 (SQuAD) & \prelim{72} & \prelim{71} & \prelim{71} & \best{\prelim{70}} & \prelim{68} \\
QA 2 (HotpotQA) & \prelim{52} & \prelim{51} & \prelim{51} & \prelim{51} & \prelim{51} \\
\midrule
Average & \prelim{92.3} & \best{\prelim{88.8}} & \prelim{87.6} & \best{\prelim{69.9}} & \prelim{68.6} \\
\bottomrule
\end{tabular}
\end{table}

\begin{table}[t]
\centering
\small
\caption{RULER at 8K tokens on \mbox{Qwen3-8B-Base}, per task (100 examples each); budgets and bold as in \cref{tab:ruler-full}, and KVzip, the version matched to the official code, at 10\%.}
\label{tab:ruler8k-full}
\begin{tabular}{@{}lccccccc@{}}
\toprule
Task & Full & Razor + \method{} & Razor & CAKE + \method{} & CAKE & KVzip + \method{} & KVzip \\
\midrule
NIAH single 1 & \prelim{100} & \prelim{100} & \prelim{100} & \prelim{100} & \prelim{100} & \prelim{100} & \prelim{100} \\
NIAH single 2 & \prelim{100} & \prelim{100} & \prelim{100} & \prelim{100} & \prelim{100} & \prelim{100} & \prelim{100} \\
NIAH single 3 & \prelim{100} & \prelim{100} & \prelim{100} & \prelim{6} & \best{\prelim{8}} & \prelim{100} & \prelim{100} \\
NIAH multi-key 1 & \prelim{99} & \prelim{99} & \prelim{99} & \prelim{99} & \prelim{99} & \prelim{92} & \prelim{92} \\
NIAH multi-key 2 & \prelim{99} & \prelim{99} & \prelim{99} & \best{\prelim{46}} & \prelim{42} & \prelim{100} & \prelim{100} \\
NIAH multi-key 3 & \prelim{100} & \prelim{100} & \prelim{100} & \prelim{8} & \prelim{8} & \prelim{100} & \prelim{100} \\
NIAH multi-value & \prelim{98.8} & \best{\prelim{80.3}} & \prelim{74.8} & \best{\prelim{69.3}} & \prelim{62.8} & \best{\prelim{91.3}} & \prelim{83.8} \\
NIAH multi-query & \prelim{99.5} & \best{\prelim{98.8}} & \prelim{97.5} & \best{\prelim{95.8}} & \prelim{93} & \best{\prelim{92.8}} & \prelim{84} \\
Variable tracking & \prelim{100} & \best{\prelim{96}} & \prelim{90} & \prelim{100} & \prelim{100} & \prelim{100} & \prelim{100} \\
Common words & \prelim{98.6} & \best{\prelim{93.1}} & \prelim{89.8} & \best{\prelim{54.1}} & \prelim{49.6} & \best{\prelim{37.5}} & \prelim{31.3} \\
Frequent words & \prelim{89.3} & \prelim{88} & \best{\prelim{89.3}} & \best{\prelim{84.3}} & \prelim{77.3} & \best{\prelim{75.3}} & \prelim{70} \\
QA 1 (SQuAD) & \prelim{81} & \best{\prelim{82}} & \prelim{81} & \prelim{77} & \prelim{77} & \prelim{82} & \prelim{82} \\
QA 2 (HotpotQA) & \prelim{57} & \prelim{57} & \prelim{57} & \best{\prelim{56}} & \prelim{55} & \best{\prelim{56}} & \prelim{54} \\
\midrule
Average & \prelim{94.0} & \best{\prelim{91.8}} & \prelim{90.6} & \best{\prelim{68.9}} & \prelim{67.1} & \best{\prelim{86.7}} & \prelim{84.4} \\
\bottomrule
\end{tabular}
\end{table}

\begin{table}[t]
\centering
\small
\caption{Compress once, ask four questions (\mbox{Qwen3-0.6B}, test set, 15\% of the cache, $n=20$). Exact match when the first question (Q1) is visible at compression time, and when none is. Best compressed result per column in bold.}
\label{tab:shift}
\setlength{\tabcolsep}{4pt}
\begin{tabular}{@{}lccc@{}}
\toprule
& \multicolumn{2}{c}{Q1 visible} & None visible \\
\cmidrule(lr){2-3}\cmidrule(lr){4-4}
Method & Q1 & Q2--Q4 & all \\
\midrule
Full attention & \prelim{1.00} & \prelim{0.93} & \prelim{0.95} \\
\midrule
RazorAttention + \method{} & \prelim{0.95} & \prelim{0.68} & \prelim{0.75} \\
RazorAttention + state & \prelim{0.95} & \prelim{0.70} & \prelim{0.75} \\
RazorAttention & \prelim{0.95} & \prelim{0.57} & \prelim{0.51} \\
KVzip + \method{} & \best{\prelim{1.00}} & \best{\prelim{0.92}} & \best{\prelim{0.90}} \\
KVzip & \prelim{0.95} & \prelim{0.30} & \prelim{0.24} \\
CAKE + \method{} & \prelim{0.70} & \prelim{0.45} & \prelim{0.00} \\
CAKE + state & \prelim{0.70} & \prelim{0.43} & \prelim{0.00} \\
CAKE & \prelim{0.60} & \prelim{0.33} & \prelim{0.00} \\
SnapKV & \prelim{0.65} & \prelim{0.38} & \prelim{0.00} \\
StreamingLLM & \prelim{0.20} & \prelim{0.10} & \prelim{0.13} \\
\bottomrule
\end{tabular}
\end{table}

\Cref{tab:budgets,tab:main35} give every baseline at 15\%, 25\% and 35\% of the cache on \mbox{Qwen3-0.6B}, and \cref{tab:scale8b-full} gives the per-task results on \mbox{Qwen3-8B}.

\Cref{tab:forms} compares several summaries fitted layer by layer.
A single state is more memory-efficient than banks of states with different memory horizons: at equal memory, a three-state bank beats a single wider state by only \prelim{0.02}--\prelim{0.04} in recovery ratio, and, jointly calibrated, the three-state bank does not beat a window extension of its own size (\prelim{+0.06} nats, CI [\prelim{$-0.07$}, \prelim{0.16}]).

\begin{table}[t]
\centering
\small
\caption{Six compressed layers of \mbox{Qwen3-0.6B} ($N=8$K, test books). ``Window + $E$'' keeps $E$ more exact tokens per KV head; ``state'' is a bf16 recurrent state (65 token-equivalents). Gains are relative to the window extension with the same memory, with 95\% intervals. Best compressed result per column in bold.}
\label{tab:worth-full}
\setlength{\tabcolsep}{5pt}
\resizebox{0.9\linewidth}{!}{%
\begin{tabular}{@{}lccccc@{}}
\toprule
Configuration of the six layers & Window & Extra memory & Key-token NLL & Gain vs.\ equal memory & Multi-turn EM \\
\midrule
No compression (full attention) & -- & -- & \prelim{0.70} & -- & \prelim{0.99} \\
\midrule
Window only & 256 & 0 & \prelim{1.85} & -- & \prelim{0.91} \\
Window + 65 & 321 & 65 & \prelim{1.79} & -- & \prelim{0.91} \\
Window + 193 & 449 & 193 & \prelim{1.61} & -- & \prelim{0.90} \\
Window + 385 & 641 & 385 & \prelim{1.47} & -- & \prelim{0.91} \\
\midrule
State, fitted layer by layer & 256 & 65 & \prelim{1.79} & \prelim{+0.01} [\prelim{$-0.10$}, \prelim{0.09}] & \best{\prelim{0.96}} \\
State, jointly calibrated (seed 1) & 256 & 65 & \prelim{1.57} & \prelim{+0.23} [\prelim{0.13}, \prelim{0.31}] & \prelim{0.94} \\
State, jointly calibrated (seed 2) & 256 & 65 & \prelim{1.60} & \prelim{+0.19} [\prelim{0.09}, \prelim{0.28}] & \prelim{0.95} \\
State, jointly calibrated (seed 3) & 256 & 65 & \prelim{1.55} & \best{\prelim{+0.24}} [\prelim{0.16}, \prelim{0.32}] & \prelim{0.95} \\
\midrule
Window + 64, plus state & 320 & 129 & \prelim{1.54} & \prelim{+0.15} [\prelim{0.02}, \prelim{0.26}] & \best{\prelim{0.96}} \\
Window + 320, plus state & 576 & 385 & \best{\prelim{1.35}} & \prelim{+0.12} [\prelim{0.05}, \prelim{0.18}] & \prelim{0.95} \\
\bottomrule
\end{tabular}}
\end{table}

\begin{table*}[h]
\centering
\small
\caption{\mbox{Qwen3-0.6B}, test books, 15\% of the full cache, equal memory. Key-token NLL (lower is better) and exact match. ``+ \method{}'': learned correction of two means (about 1 token-equivalent per KV head). ``+ state'': jointly calibrated recurrent state (65 token-equivalents). Best per column in bold.}
\label{tab:main15}
\setlength{\tabcolsep}{4pt}
\begin{tabular}{@{}lcccccc@{}}
\toprule
Method & Key-token NLL & Single needle & Multi-key & Multi-value & Var.\ tracking & Multi-turn \\
\midrule
RazorAttention + \method{} & \prelim{1.58} & \best{\prelim{1.00}} & \prelim{0.90} & \prelim{0.70} & \prelim{0.11} & \prelim{0.91} \\
RazorAttention + state & \prelim{1.54} & \best{\prelim{1.00}} & \prelim{0.90} & \prelim{0.69} & \prelim{0.10} & \prelim{0.90} \\
RazorAttention & \prelim{2.61} & \best{\prelim{1.00}} & \prelim{0.95} & \prelim{0.64} & \prelim{0.09} & \prelim{0.70} \\
\midrule
CAKE + state & \prelim{2.79} & \prelim{0.85} & \prelim{0.55} & \prelim{0.35} & \prelim{0.24} & \prelim{0.55} \\
CAKE + ResKV & \prelim{2.99} & \prelim{0.80} & \prelim{0.60} & \prelim{0.36} & \prelim{0.24} & \prelim{0.44} \\
CAKE & \prelim{3.10} & \prelim{0.80} & \prelim{0.65} & \prelim{0.29} & \prelim{0.23} & \prelim{0.49} \\
\midrule
KVzip + \method{} & \best{\prelim{0.81}} & \best{\prelim{1.00}} & \best{\prelim{1.00}} & \best{\prelim{0.81}} & \best{\prelim{0.35}} & \best{\prelim{0.96}} \\
KVzip & \prelim{1.29} & \best{\prelim{1.00}} & \best{\prelim{1.00}} & \prelim{0.41} & \prelim{0.31} & \prelim{0.61} \\
SnapKV & \prelim{3.24} & \prelim{0.80} & \prelim{0.60} & \prelim{0.31} & \prelim{0.30} & \prelim{0.41} \\
StreamingLLM & \prelim{3.17} & \prelim{0.10} & \prelim{0.05} & \prelim{0.03} & \prelim{0.00} & \prelim{0.06} \\
\bottomrule
\end{tabular}
\end{table*}

\begin{table}[t]
\centering
\small
\caption{Key-token NLL of \mbox{Qwen3-0.6B} on test books across budgets (lower is better). \method{} is added to CAKE at 5\% and 10\%, where RazorAttention is infeasible, and to RazorAttention from 15\% on; the gain row is its improvement over the method it is added to, with 95\% intervals. $^\dagger$Exploratory, not registered: CAKE + \method{} at 15\%, added for \cref{fig:budgets} (\cref{app:record}, test 10). KVzip (matched): the version matched to the official code (\cref{app:baselines}; registration 9), with \method{} at 5--25\% (at 25\% reported, not tested: KVzip qualified there only on the multi-turn tasks). LightTransfer uses only 3.3\% of the cache at the 5\% budget. Best per budget in bold.}
\label{tab:budgets}
\setlength{\tabcolsep}{4pt}
\resizebox{\linewidth}{!}{%
\begin{tabular}{@{}lcccccc@{}}
\toprule
Method & 5\% & 10\% & 15\% & 25\% & 35\% & 50\% \\
\midrule
\method{} & \prelim{3.78} & \prelim{3.19} & \prelim{1.58} & \prelim{1.13} & \prelim{0.93} & \prelim{0.81} \\
\quad gain [95\% CI] & \prelim{0.26} [\prelim{0.18}, \prelim{0.35}] & \prelim{0.32} [\prelim{0.22}, \prelim{0.44}] & \prelim{1.04} [\prelim{0.83}, \prelim{1.24}] & \prelim{0.35} [\prelim{0.24}, \prelim{0.48}] & \prelim{0.17} [\prelim{0.09}, \prelim{0.26}] & \prelim{0.07} [\prelim{0.02}, \prelim{0.14}] \\
CAKE + \method{}$^\dagger$ & -- & -- & \prelim{2.71} & -- & -- & -- \\
\quad gain [95\% CI] & -- & -- & \prelim{0.39} [\prelim{0.26}, \prelim{0.54}] & -- & -- & -- \\
KVzip (matched) + \method{} & \best{\prelim{1.64}} & \best{\prelim{1.02}} & \best{\prelim{0.84}} & \best{\prelim{0.74}} & -- & -- \\
\quad gain [95\% CI] & \prelim{1.01} [\prelim{0.85}, \prelim{1.18}] & \prelim{0.65} [\prelim{0.46}, \prelim{0.85}] & \prelim{0.48} [\prelim{0.32}, \prelim{0.66}] & \prelim{0.26} [\prelim{0.17}, \prelim{0.36}] & -- & -- \\
\midrule
RazorAttention & -- & -- & \prelim{2.61} & \prelim{1.49} & \prelim{1.10} & \prelim{0.89} \\
KVzip & \prelim{2.94} & \prelim{1.60} & \prelim{1.29} & \prelim{1.06} & \best{\prelim{0.81}} & \best{\prelim{0.72}} \\
KVzip (matched) & \prelim{2.65} & \prelim{1.67} & \prelim{1.31} & \prelim{1.00} & -- & -- \\
CAKE + ResKV & \prelim{3.94} & \prelim{3.43} & \prelim{2.99} & \prelim{2.33} & \prelim{1.85} & \prelim{1.46} \\
CAKE & \prelim{4.04} & \prelim{3.51} & \prelim{3.10} & \prelim{2.35} & \prelim{1.85} & \prelim{1.47} \\
SnapKV + ResKV & \prelim{4.13} & \prelim{3.56} & \prelim{3.17} & \prelim{2.43} & \prelim{2.00} & \prelim{1.59} \\
SnapKV & \prelim{4.18} & \prelim{3.62} & \prelim{3.24} & \prelim{2.45} & \prelim{1.98} & \prelim{1.58} \\
StreamingLLM & \prelim{4.54} & \prelim{3.65} & \prelim{3.17} & \prelim{2.48} & \prelim{2.10} & \prelim{1.67} \\
LightTransfer & \prelim{5.10} & \prelim{5.08} & \prelim{5.00} & \prelim{4.38} & \prelim{3.27} & \prelim{1.92} \\
\bottomrule
\end{tabular}}
\end{table}

\begin{table}[t]
\centering
\small
\caption{Test books, $N=8$K, 35\% of the full cache. Best per column in bold.}
\label{tab:main35}
\setlength{\tabcolsep}{4pt}
\begin{tabular}{@{}lcccccc@{}}
\toprule
Method & Key-token NLL & Single & Multi-key & Multi-value & Var.\ track. & Multi-turn \\
\midrule
RazorAttention + \method{} & \best{\prelim{0.93}} & \best{\prelim{1.00}} & \prelim{0.90} & \best{\prelim{0.74}} & \prelim{0.19} & \best{\prelim{0.86}} \\ %
RazorAttention & \prelim{1.10} & \best{\prelim{1.00}} & \prelim{0.95} & \prelim{0.65} & \prelim{0.16} & \prelim{0.84} \\
CAKE & \prelim{1.85} & \prelim{0.95} & \best{\prelim{1.00}} & \best{\prelim{0.74}} & \prelim{0.39} & \prelim{0.84} \\
SnapKV & \prelim{1.99} & \prelim{0.95} & \prelim{0.95} & \prelim{0.71} & \best{\prelim{0.40}} & \best{\prelim{0.86}} \\
StreamingLLM & \prelim{2.10} & \prelim{0.35} & \prelim{0.20} & \prelim{0.17} & \prelim{0.11} & \prelim{0.31} \\
LightTransfer & \prelim{3.27} & \prelim{0.05} & \prelim{0.00} & \prelim{0.16} & \prelim{0.00} & \prelim{0.17} \\
\bottomrule
\end{tabular}
\end{table}

\begin{table}[t]
\centering
\small
\caption{Layer-local recovery ratio $r$ of different summaries on the six compressed layers of \cref{sec:exp-joint} (validation, median over layers): the fraction of the error remaining after an equal-memory window extension that the summary removes. Memory is in token-equivalents for an fp32 / bf16 state. Best per column in bold.}
\label{tab:forms}
\setlength{\tabcolsep}{5pt}
\begin{tabular}{@{}lccccc@{}}
\toprule
Summary & Trained & Memory & $r$ (fp32) & $r$ (bf16) & Layers with $r\ge0.25$ \\
\midrule
Mean-value token & no & 2 / 1 & \prelim{0.09} & \prelim{0.09} & \prelim{0/6} \\
Moments (MomentKV-style) & no & 130 / 65 & \prelim{$-0.05$} & \prelim{0.04} & \prelim{0/6} \\
Single state & yes & 129 / 65 & \best{\prelim{0.47}} & \best{\prelim{0.52}} & \best{\prelim{5/6}} \\
Single state, $3\times$ key width & yes & 385 / 193 & \prelim{0.26} & \prelim{0.42} & \prelim{3/6} \\
Two-state bank & yes & 257 / 129 & \prelim{0.38} & \prelim{0.48} & \prelim{4/6} \\
Three-state bank & yes & 385 / 193 & \prelim{0.29} & \prelim{0.44} & \prelim{3/6} \\
\bottomrule
\end{tabular}
\end{table}

\begin{table}[t]
\centering
\small
\caption{\mbox{Qwen3-8B-Base}, test books: key-token NLL, the gain of \method{} over the same eviction method with its 95\% interval, and exact match per task (summarized in \cref{fig:budgets}); the upper part uses $N=8$K and $W=256$. Key-token NLL is lower-is-better; StreamingLLM at the same budget defines which tasks are deciding. RazorAttention is infeasible below about 20\%. Each \method{} result was committed before its competitors' results were read, except on the matched KVzip, whose baselines decided which settings were tested. KVzip (matched): the version matched to the official code (\cref{app:baselines}; registration 9); $^\dagger$reported, not tested, because the matched KVzip is within 0.30 nats of full attention there. Bold: best per column within each budget.}
\label{tab:scale8b-full}
\setlength{\tabcolsep}{4pt}
\resizebox{\linewidth}{!}{%
\begin{tabular}{@{}llccccccc@{}}
\toprule
Cache & Method & Key-token NLL & Gain & Single needle & Multi-key & Multi-value & Var.\ tracking & Multi-turn \\
\midrule
100\% & Full attention & \prelim{0.68} & -- & \prelim{1.00} & \prelim{1.00} & \prelim{0.98} & \prelim{0.29} & \prelim{1.00} \\
\midrule
5\% & CAKE + \method{} & \prelim{3.27} & \prelim{0.221} [\prelim{0.137}, \prelim{0.312}] & \best{\prelim{1.00}} & \best{\prelim{1.00}} & \prelim{0.41} & \prelim{0.04} & \prelim{0.66} \\
     & CAKE & \prelim{3.49} & -- & \best{\prelim{1.00}} & \best{\prelim{1.00}} & \prelim{0.36} & \prelim{0.00} & \prelim{0.66} \\
     & StreamingLLM & \prelim{3.97} & -- & \prelim{0.00} & \prelim{0.00} & \prelim{0.00} & \prelim{0.00} & \prelim{0.00} \\
     & KVzip (matched) + \method{} & \best{\prelim{2.20}} & \prelim{0.617} [\prelim{0.480}, \prelim{0.760}] & \prelim{0.80} & \prelim{0.65} & \best{\prelim{0.44}} & \best{\prelim{0.10}} & \best{\prelim{0.90}} \\
     & KVzip (matched) & \prelim{2.82} & -- & \prelim{0.85} & \prelim{0.80} & \prelim{0.28} & \prelim{0.05} & \prelim{0.89} \\
\midrule
10\% & CAKE + \method{} & \prelim{2.40} & \prelim{0.212} [\prelim{0.127}, \prelim{0.317}] & \best{\prelim{1.00}} & \best{\prelim{1.00}} & \prelim{0.88} & \prelim{0.15} & \prelim{0.93} \\
     & CAKE & \prelim{2.61} & -- & \best{\prelim{1.00}} & \best{\prelim{1.00}} & \prelim{0.76} & \prelim{0.09} & \prelim{0.94} \\
     & StreamingLLM & \prelim{3.21} & -- & \prelim{0.05} & \prelim{0.00} & \prelim{0.01} & \prelim{0.00} & \prelim{0.00} \\
     & KVzip (matched) + \method{} & \best{\prelim{1.01}} & \prelim{0.261} [\prelim{0.184}, \prelim{0.347}] & \best{\prelim{1.00}} & \best{\prelim{1.00}} & \best{\prelim{0.95}} & \prelim{0.23} & \best{\prelim{0.99}} \\
     & KVzip (matched) & \prelim{1.27} & -- & \best{\prelim{1.00}} & \best{\prelim{1.00}} & \prelim{0.90} & \best{\prelim{0.24}} & \best{\prelim{0.99}} \\
\midrule
15\% & CAKE + \method{} & \prelim{1.97} & \prelim{0.117} [\prelim{0.015}, \prelim{0.210}] & \best{\prelim{1.00}} & \best{\prelim{1.00}} & \prelim{0.93} & \prelim{0.20} & \prelim{0.99} \\
     & CAKE & \prelim{2.09} & -- & \best{\prelim{1.00}} & \best{\prelim{1.00}} & \prelim{0.85} & \prelim{0.15} & \prelim{0.99} \\
     & StreamingLLM & \prelim{2.68} & -- & \prelim{0.10} & \prelim{0.05} & \prelim{0.03} & \prelim{0.00} & \prelim{0.06} \\
      & KVzip + \method{} & \best{\prelim{0.83}} & \prelim{0.071} [\prelim{0.038}, \prelim{0.105}] & \best{\prelim{1.00}} & \best{\prelim{1.00}} & \prelim{0.98} & \prelim{0.34} & \best{\prelim{1.00}} \\
      & KVzip & \prelim{0.90} & -- & \best{\prelim{1.00}} & \best{\prelim{1.00}} & \prelim{0.95} & \best{\prelim{0.36}} & \best{\prelim{1.00}} \\
      & KVzip (matched) + \method{} & \prelim{0.88} & \prelim{0.079} [\prelim{0.045}, \prelim{0.115}]$^\dagger$ & \best{\prelim{1.00}} & \best{\prelim{1.00}} & \best{\prelim{0.99}} & \prelim{0.31} & \best{\prelim{1.00}} \\
      & KVzip (matched) & \prelim{0.96} & -- & \best{\prelim{1.00}} & \best{\prelim{1.00}} & \prelim{0.96} & \prelim{0.35} & \best{\prelim{1.00}} \\
\midrule
25\% & RazorAttention + \method{} & \prelim{1.10} & \prelim{0.256} [\prelim{0.198}, \prelim{0.315}] & \best{\prelim{1.00}} & \best{\prelim{1.00}} & \prelim{0.89} & \prelim{0.09} & \best{\prelim{1.00}} \\
     & RazorAttention & \prelim{1.36} & -- & \best{\prelim{1.00}} & \best{\prelim{1.00}} & \prelim{0.89} & \prelim{0.06} & \best{\prelim{1.00}} \\
     & StreamingLLM & \prelim{2.01} & -- & \prelim{0.25} & \prelim{0.10} & \prelim{0.08} & \prelim{0.01} & \prelim{0.18} \\
      & KVzip & \prelim{0.79} & -- & \best{\prelim{1.00}} & \best{\prelim{1.00}} & \best{\prelim{0.99}} & \best{\prelim{0.34}} & \best{\prelim{1.00}} \\
      & KVzip (matched) & \best{\prelim{0.77}} & -- & \best{\prelim{1.00}} & \best{\prelim{1.00}} & \best{\prelim{0.99}} & \prelim{0.31} & \best{\prelim{1.00}} \\
\midrule
35\% & RazorAttention + \method{} & \best{\prelim{0.91}} & \prelim{0.099} [\prelim{0.057}, \prelim{0.145}] & \best{\prelim{1.00}} & \best{\prelim{1.00}} & \best{\prelim{0.91}} & \best{\prelim{0.10}} & \best{\prelim{1.00}} \\
     & RazorAttention & \prelim{1.01} & -- & \best{\prelim{1.00}} & \best{\prelim{1.00}} & \prelim{0.89} & \prelim{0.09} & \best{\prelim{1.00}} \\
     & StreamingLLM & \prelim{1.54} & -- & \prelim{0.35} & \prelim{0.20} & \prelim{0.23} & \best{\prelim{0.10}} & \prelim{0.33} \\
\midrule
50\% & RazorAttention + \method{} & \best{\prelim{0.81}} & \prelim{0.039} [\prelim{0.005}, \prelim{0.077}] & \best{\prelim{1.00}} & \best{\prelim{1.00}} & \best{\prelim{0.96}} & \prelim{0.25} & \best{\prelim{1.00}} \\
     & RazorAttention & \prelim{0.85} & -- & \best{\prelim{1.00}} & \best{\prelim{1.00}} & \prelim{0.95} & \best{\prelim{0.28}} & \prelim{0.99} \\
     & StreamingLLM & \prelim{1.16} & -- & \prelim{0.50} & \prelim{0.60} & \prelim{0.33} & \prelim{0.25} & \prelim{0.50} \\
\midrule
\multicolumn{9}{@{}l}{\emph{16K tokens, 1,024-token window}} \\
100\% & Full attention & \prelim{0.71} & -- & \prelim{1.00} & \prelim{0.95} & \prelim{0.96} & \prelim{0.34} & \prelim{1.00} \\
\midrule
10\% & CAKE + \method{} & \best{\prelim{2.93}} & \prelim{0.263} [\prelim{0.154}, \prelim{0.392}] & \best{\prelim{1.00}} & \best{\prelim{0.95}} & \best{\prelim{0.86}} & \best{\prelim{0.10}} & \best{\prelim{1.00}} \\
     & CAKE + \method{} (8K calibration) & \prelim{2.98} & \prelim{0.212} [\prelim{0.125}, \prelim{0.313}] & \best{\prelim{1.00}} & \best{\prelim{0.95}} & \prelim{0.84} & \best{\prelim{0.10}} & \best{\prelim{1.00}} \\
     & CAKE & \prelim{3.19} & -- & \best{\prelim{1.00}} & \best{\prelim{0.95}} & \prelim{0.81} & \prelim{0.08} & \best{\prelim{1.00}} \\
     & StreamingLLM & \prelim{4.46} & -- & \prelim{0.05} & \prelim{0.00} & \prelim{0.04} & \prelim{0.00} & \prelim{0.00} \\
\midrule
25\% & RazorAttention + \method{} & \best{\prelim{1.20}} & \prelim{0.344} [\prelim{0.254}, \prelim{0.447}] & \best{\prelim{1.00}} & \best{\prelim{0.95}} & \best{\prelim{0.90}} & \best{\prelim{0.14}} & \best{\prelim{1.00}} \\
     & RazorAttention + \method{} (8K calibration) & \prelim{1.28} & \prelim{0.260} [\prelim{0.155}, \prelim{0.374}] & \best{\prelim{1.00}} & \best{\prelim{0.95}} & \prelim{0.88} & \prelim{0.11} & \prelim{0.99} \\
     & RazorAttention & \prelim{1.54} & -- & \best{\prelim{1.00}} & \best{\prelim{0.95}} & \prelim{0.88} & \prelim{0.10} & \prelim{0.98} \\
     & StreamingLLM & \prelim{2.66} & -- & \prelim{0.25} & \prelim{0.10} & \prelim{0.10} & \prelim{0.01} & \prelim{0.18} \\
\midrule
\multicolumn{9}{@{}l}{\emph{32K tokens, 2,048-token window (key-token NLL on 18 of 20 documents)}} \\
100\% & Full attention & \prelim{0.79} & -- & \prelim{1.00} & \prelim{0.90} & \prelim{0.88} & \prelim{0.45} & \prelim{1.00} \\
\midrule
25\% & RazorAttention + \method{} & \best{\prelim{1.25}} & \prelim{0.321} [\prelim{0.203}, \prelim{0.445}] & \best{\prelim{1.00}} & \best{\prelim{0.90}} & \best{\prelim{0.84}} & \best{\prelim{0.19}} & \prelim{0.98} \\
     & RazorAttention & \prelim{1.57} & -- & \best{\prelim{1.00}} & \best{\prelim{0.90}} & \prelim{0.76} & \best{\prelim{0.19}} & \best{\prelim{0.99}} \\
     & StreamingLLM & \prelim{3.16} & -- & \prelim{0.25} & \prelim{0.10} & \prelim{0.11} & \prelim{0.08} & \prelim{0.16} \\
\bottomrule
\end{tabular}}
\end{table}

\section{Recurrent-state variant}
\label{app:state}

Each compressed head can fold its discarded tokens into a recurrent state instead of using \method{}'s contribution correction.
The state is computed from the cached keys and values alone, so that a head can be compressed after the prompt has been processed.
The rotary position encoding is an orthogonal rotation per position, so it is undone exactly: $k^{\text{pre}}_j=R(-j)\,k_j$ (in Qwen3, this is the key after its normalization, which precedes the rotation).
Keys and values pass through per-head linear maps initialized to the identity, $\kt_j=\mathrm{L2norm}(\phi_k(k^{\text{pre}}_j))$ and $\vt_j=\phi_v(v_j)$.
A state $S\in\R^{d_k\times d_v}$ is then updated with the Gated DeltaNet-2 rule~\citep{gdn2}:
\begin{equation}
S_j=\big(I-\kt_j\,(b_j\odot\kt_j)^\top\big)\,\mathrm{Diag}(\alpha_j)\,S_{j-1}+\kt_j\,(w_j\odot\vt_j)^\top ,
\label{eq:gdn2}
\end{equation}
where $\alpha_j$ (per-channel decay), $b_j$ (erase) and $w_j$ (write) are produced by a small network from $[k^{\text{pre}}_j;v_j]$.
The state stores key--value associations: the erase term removes what is already stored under $\kt_j$ before the new value is written.
Its output replaces the correction $g$: $\hatoE=\bar v_\Eset+W_o'\,\mathrm{RMSNorm}(S^\top\qt)$, where $\qt$ is the un-rotated, mapped query and $W_o'$ starts at zero.
The share correction $f$ is the same as in \method{}.
One bf16 state of size $128\times128$ costs 64 token-equivalents; with the statistics, 65.
A further variant splits the state into a bank of states with different decay bands (\cref{tab:forms}).

\subsection*{Implementation details}
\label{app:impl}

\paragraph{Gates.}
Per state, a two-layer MLP on $[k^{\text{pre}}_j;v_j]$ outputs the band logit for each decay channel, the erase gate and the write gate.
The MLP has hidden width 32 and SiLU activations, and its output layer starts at zero, so each gate starts at its bias.
Decay logits are initialized at the geometric midpoint of each band (the reported variant has one band, 1 to $10^6$ tokens, so 1,000 tokens); erase and write biases start at 0, a gate value of 0.5.
The untrained state therefore equals the mean-token compensation.

\paragraph{Erase guard.}
Following the reference GDN-2 implementation, the channel-wise erase vector $e=b\odot\kt$ is shrunk toward its component along $\kt$.
This keeps the transition $(I-\kt e^\top)\mathrm{Diag}(\alpha)$ at spectral norm at most one.
With $\|\kt\|=1$, write $e=a\kt+\rho u$ with $u\perp\kt$.
The top singular value of $I-\kt e^\top$ is at most $c=1/\max_c\alpha_c$ if and only if $\rho^2\le(c^2-1)\big(1-(1-a)^2/c^2\big)$.
We scale the orthogonal part to satisfy this with a small margin and use a straight-through gradient.

\paragraph{Surprise gating (bank variant only).}
In the three-state bank (\cref{tab:forms}), the long-range state's write gate is multiplied by $\sigma(\gamma(s_j-\theta))$ with $s_j=\|\vt_j-S^{\top}\kt_j\|/\|\vt_j\|$.
For chunkwise parallelism, $s_j$ is computed against the state at the start of the current chunk (lagged by at most one chunk).
$\gamma$ and $\theta$ are learned per KV head, starting at 4 and 0.5. The reported single-state variant does not use surprise gating.

\paragraph{Calibration recipe (\method{} and the state).}
Adam with learning rate $3\times10^{-4}$ and default momentum terms, cosine decay over the run, no weight decay or gradient clipping.
Each step uses one 8K-token PG-19 training book (128 books in total); the KL divergence to the full model is computed at 512 positions sampled among the last 1,024.
Validation KL is measured on two validation books every 25 steps.
Training runs 200 steps and is extended by 100 steps while the validation KL improves by more than 1\% (cap 300 on \mbox{Qwen3-8B}, 600 on \mbox{Qwen3-0.6B}).
Statistics and attention are computed in fp32; weights are fp32 on \mbox{Qwen3-0.6B} and bf16 on \mbox{Qwen3-8B}. Resumed runs restore the data order and learning-rate schedule but restart the optimizer state.
The recipe is not trained to convergence: on \mbox{Qwen3-0.6B} (RazorAttention at 15\%, validation), 600 steps instead of 200 lower \method{}'s key-token NLL by a further \prelim{0.12} nats (CI [\prelim{0.09}, \prelim{0.16}]), so the gains we report are conservative (registration 2).
On \mbox{Qwen3-8B}, each calibration took 35--37 minutes on one RTX PRO 6000 GPU; calibrating at 16K instead of reusing the 8K calibration adds \prelim{0.085} nats on RazorAttention at 25\% (CI [\prelim{0.05}, \prelim{0.12}]).

\section{Whole-layer allocation}
\label{app:alloc}
\label{sec:method-alloc}
\label{sec:exp-layers}

Before \method{}, we evaluated a different design: each layer is kept exact, reduced to sinks and a window, or reduced to sinks, a window and a jointly calibrated recurrent state, with the modes chosen under a memory budget by a greedy knapsack on each layer's measured loss.
\paragraph{Results.}
This design fails at low budgets (\cref{tab:test15}).
At 15\% the allocator keeps three layers exact and compresses 22, whose window holds only the 260 most recent tokens.
Key-token NLL (\prelim{3.20}) is no better than StreamingLLM's, and every retrieval task fails (\prelim{0.00}).
At 35\% retrieval stays near zero.
Needle answers depend on specific distant tokens, which survive only in the few exact layers.
Without the \textsc{fold} option the allocator is far worse still (\prelim{4.51}), so the state carries real information; the design simply keeps too few exact tokens per head.
Two further findings: calibrating one set of modules over randomly sampled allocations is \prelim{0.11}--\prelim{0.31} nats worse on validation than calibrating each allocation, and layer roles are stable enough across inputs that a fixed allocation is within about \prelim{1\%} of a per-input one.

\begin{table}[t]
\centering
\small
\caption{Whole-layer allocation vs.\ selection at 15\% of the cache (test books). Best per column in bold.}
\label{tab:test15}
\begin{tabular}{@{}lcccc@{}}
\toprule
Method & Key-token NLL & Single needle & Multi-key & Multi-turn \\
\midrule
Whole-layer allocation (window + state) & \prelim{3.20} & \prelim{0.00} & \prelim{0.00} & \prelim{0.00} \\
Whole-layer keep-or-drop (no state) & \prelim{4.51} & \prelim{0.00} & \prelim{0.00} & \prelim{0.00} \\
StreamingLLM & \prelim{3.17} & \prelim{0.10} & \prelim{0.05} & \prelim{0.06} \\
CAKE & \prelim{3.10} & \prelim{0.80} & \prelim{0.65} & \prelim{0.49} \\
RazorAttention & \best{\prelim{2.61}} & \best{\prelim{1.00}} & \best{\prelim{0.95}} & \best{\prelim{0.70}} \\
\bottomrule
\end{tabular}
\end{table}

\section{Extended related work}
\label{app:related}

\paragraph{Training-free corrections of the discarded attention.}
Keyformer~\citep{keyformer} observes that discarding tokens changes the distribution of the remaining attention scores, and adds Gumbel noise to the score it uses to choose which tokens to keep; the attention used for generation is not corrected.
Two recent methods correct it by keeping a random sample of the prompt's entries, drawn with known probabilities, instead of a deterministic top-$k$: \citet{probeviction} sample entries from a score-based proposal and reweight them by self-normalized importance sampling, and \citet{evictcert} keep each remaining token with a probability proportional to its score, add the log of its inverse probability to the token's logit, and derive a per-step error certificate from the sample.
\citet{evictcert} also prove that no estimator computed only from what a deterministic eviction keeps, with selection that does not read the values, is consistent for its own error.
On reasoning traces, \citet{randomattn} find that evicting uniformly at random within each head, with the prompt kept, matches scored eviction.
\method{} instead stores the discarded tokens' mean key and value and learns a correction of them.
Our training-free comparisons (\cref{sec:keep-or-summarize}, \cref{app:baselines}) cover fixed statistics of the discarded tokens, not sampling-based corrections.

\paragraph{Learned memories of discarded tokens.}
LESS~\citep{less} pairs eviction with a constant-size low-rank state.
Infini-attention~\citep{infiniattention} adds a compressive memory to segment attention.
IndexMem~\citep{indexmem} writes evicted tokens into a decayed fast-weight memory.
AHN~\citep{ahn} folds tokens that leave a sliding window into one recurrent state per head in every layer of a frozen model.
LoLA~\citep{lola} keeps hard-to-memorize key--value pairs in a sparse exact cache next to a linear state.

\paragraph{Linearized and hybrid models.}
Distillation and linearization convert attention layers of pretrained models into recurrent ones~\citep{mambainllama,lolcats,keytolinear}.
Jet-Nemotron~\citep{jetnemotron} and Morphing~\citep{flashmorph,onpolicymorph} search for which layers keep full attention.
These produce fixed hybrids that are fine-tuned or searched once.
\method{} leaves every pretrained layer intact and only adds a compensation to heads whose tokens an eviction method discards.
Concurrently with our work, Turnout~\citep{turnout} adds a distilled linear-attention path to each layer of a frozen reasoning model, and a reinforcement-learned policy switches layers from full to linear attention during generation, rebuilding the linear state from cached keys, values and gates.
Our recurrent-state variant (\cref{app:state}) shares the idea of building a state from the cache.
\method{} differs in what it compensates (tokens discarded within each head by an eviction method, rather than whole layers), in using two means instead of a state, and in its target workload (long inputs and multi-turn use rather than long generation).

\paragraph{What survives eviction.}
\citet{recalllocality} find that factual recall from the cache is local: once every entry of an association is evicted, recall nearly vanishes, and a later mention of the entity restores sentiment in part but facts barely.
This agrees with our finding on \mbox{Qwen3-0.6B} that \method{}'s gain concentrates where the evidence was kept, though not on \mbox{Qwen3-8B} (\cref{app:evidence}).
\citet{divergencetiming} decompose the token disagreement caused by eviction into when generation first diverges from the full model and how long it then stays diverged.

\paragraph{Error compounding and content checks.}
KVSculpt~\citep{kvsculpt} fits compact KV pairs layer by layer and observes that hidden-state errors grow by orders of magnitude from the first to the last layer, while per-layer errors correlate only weakly with the end-to-end loss.
PatchKV~\citep{patchkv} swaps its weight patches between two halves of one document's cache and finds the swapped patch much worse than the matching one.
Our shuffled-statistics control (\cref{sec:exp-mech}) applies a similar test across documents.

\paragraph{Learned corrections for quantized caches and pruned weights.}
Recovery adapters trained after compression are common for pruned weights~\citep{llmpruner} and quantized caches: \citet{kvlora} train LoRA adapters on the attention projections by self-distillation to recover quality under KV quantization.
Our equal-size adapter control (\cref{sec:exp-mech}) has the same form, applied only while decoding; that it matches a compensation of the discarded tokens questions the premise of storing more of them.
SmallKV~\citep{smallkv} instead compensates a compressed cache with the attention of a small companion model.
GuidedQuant~\citep{guidedquant} weights layer-wise quantization error by the gradient of the end loss.

\paragraph{Low-rank caches.}
Low-rank methods compress the cache along the hidden dimension rather than the token axis, and can be combined with eviction.
Palu~\citep{palu} factorizes the key and value projections and caches the low-rank intermediate states; ReCalKV~\citep{recalkv} fits its value factors in closed form to reconstruct each layer's value projection on calibration data, a layer-local objective.

\paragraph{Multi-state and multi-timescale linear memory.}
RetNet~\citep{retnet} assigns fixed decays per head.
Kimi Delta Attention~\citep{kimilinear} and GDN-2~\citep{gdn2} use channel-wise decay.
Log-Linear Attention~\citep{loglinear} keeps a logarithmic hierarchy of states.
MoM~\citep{mom}, MERLIN~\citep{merlin} and Dynamic Linear Attention~\citep{dla} route among several memory states.
Muir~\citep{muir} reports that slowly decaying state components dominate unweighted readouts, which motivates normalizing each state separately in our bank variant.
All of these architectures are trained from scratch.
We test whether banks of states with different decay bands help when summarizing a pretrained model's discarded tokens; at the context lengths we study they do not pay for their memory (\cref{tab:forms}).

\section{Baseline reimplementations}
\label{app:baselines}

All baselines are our reimplementations, from the papers and the official code where it exists, run under one protocol: exact prefill, then each KV head keeps a subset of the prompt cache, optionally with a compensation token or state; generated tokens are always kept and not charged to the budget.

\paragraph{Budget accounting.}
The budget is a fraction of each example's prompt cache, counted in bf16 token-equivalents (one cached token is its key and value); every result file records the measured fraction.
Compensation is charged to each KV head that discards anything: \method{}'s statistics and RazorAttention's compensation token cost one token-equivalent each, MomentKV-style moments $1+d/2$, and the recurrent state 65.
Selectors (SnapKV, CAKE, KVzip) pay by keeping correspondingly fewer tokens; under RazorAttention the window of the unprotected heads shrinks instead (by one token for \method{}).
A configuration that cannot meet the budget, such as RazorAttention when its protected heads alone exceed it, is reported as infeasible rather than squeezed.

\paragraph{Tuning.}
The tuning rule was fixed on 25 November 2026, before any competitor result existed.
Each method with free hyperparameters is tuned once, at 15\% on validation books, by key-token NLL (ties within 0.005 nats broken by exact match on validation seeds of the deciding tasks), and the chosen setting is used for every budget, model and context length (\cref{tab:tuning}).
StreamingLLM, KVzip, ResKV and the training-free compensations have no free hyperparameters or use the papers' fixed values.

\begin{table}[h]
\centering
\small
\caption{Hyperparameter grids and selections (15\% budget, \mbox{Qwen3-0.6B-Base}, validation books).}
\label{tab:tuning}
\begin{tabular}{@{}lll@{}}
\toprule
Method & Grid & Selected \\
\midrule
CAKE & $\tau_1\in\{0.2,1,2\}\times\tau_2\in\{0.4,1.5,3\}$ & $\tau_1=2$, $\tau_2=1.5$ \\
SnapKV & observation window $\{16,32,64\}\times$ pooling kernel $\{5,7\}$ & 32, 7 \\
RazorAttention & protected query heads $\{10,15,20\}\%$ & 10\% \\
LightTransfer & scoring queries $\{32,64\}$ & 32 \\
\bottomrule
\end{tabular}
\end{table}

\paragraph{StreamingLLM.}
Each head keeps the 4 initial tokens and the most recent ones.

\paragraph{SnapKV.}
As in the official code, the last 32 prompt queries vote for earlier tokens (fp32 softmax), the votes are average-pooled (kernel 7; the paper's default is 5), and each head keeps its top-voted tokens plus the observation window.
With grouped-query attention, votes are summed over each KV head's query group.
The budget is the same for every layer and head.

\paragraph{CAKE.}
The attention of the last 32 prompt queries sets each layer's budget in proportion to $H_l^{1/\tau_1}V_l^{1/\tau_2}$, where $H_l$ is its entropy (spatial dispersion) and $V_l$ its variance over queries (temporal shift); tokens are ranked by the mean plus 200 times the variance of the attention they receive, pooled with kernel 5.
We compute the final allocation of CAKE's cascading schedule (its Theorem 1) from one extra exact pass over the prompt; with exact prefill this gives the same decisions as the online algorithm.

\paragraph{RazorAttention.}
Retrieval heads are identified as in the paper, on 2,500 random tokens repeated four times: the 9\% of query heads with the highest induction score and the 1\% with the highest echo score are protected (10\% in total, tuned; the paper's default is 15\%).
A KV head is protected if any of its query heads is, the paper's rule for Llama-3; heads are re-identified for each model (on \mbox{Qwen3-0.6B}, 30 of 224 KV heads).
Protected heads keep the whole prompt cache.
The other heads keep 4 initial tokens, a recent window and one compensation token: the mean post-RoPE key and mean value of their discarded tokens, with logit bias $\log n$.
The window is solved per example to meet the budget, where the paper uses $\max(4000, N/5)$ tokens.

\paragraph{LightTransfer.}
A layer's laziness is the attention mass that the last 32 prompt queries put on the 4 initial and 256 most recent tokens; the laziest layers, as few as meet the budget, keep only these tokens, and the others stay exact.
We use the training-free variant, and choose the lazy layers from one exact pass over the prompt rather than a priority queue during prefill; with exact prefill the scores and ranking are the same.

\paragraph{KVzip.}
Tokens are scored by teacher-forced passes in which the model repeats the context, in chunks of 2,048 tokens; a token's score is the highest attention it receives from any query head in its group.
One top-$k$ over all layers and heads allocates the budget, the paper's default, with no protected initial or recent tokens.
The base models are used without a chat template.

\paragraph{KVzip matched to the official code.}
For the ninth registration (App.~B, test 31) we also run a version matched to the official code (commit 5d84729): the first 4 tokens take the place of the official system prompt (never evicted, included as keys when scoring, counted against the budget), with the official repeat prompts, the last 8 tokens carried into the next chunk's prompt, and chunks of 2,000 tokens.
On the same input, its chunk scores equal the official code's to within $10^{-6}$.
Our reimplementation evicts at least one of the first 4 tokens in \prelim{209} of 224 KV heads of \mbox{Qwen3-0.6B} at 15\%, and in \prelim{265} and \prelim{240} of 288 heads of \mbox{Qwen3-8B} at 15\% and 25\%; the matched version in none.
Run end to end against the official code on the same GPU (post-trained \mbox{Qwen3-8B}, 5 PG-19 validation books of 8K tokens behind the official chat-template prefix, protected in both), the matched version keeps \prelim{80\%} of the KV pairs the official code keeps at 10\% and \prelim{83\%} at 25\%, and the per-head rank correlation of the two scores has mean \prelim{0.63} and median \prelim{0.70}.
Most of the difference comes from the official loader's YaRN rope scaling (factor 4), which our runs do not use (8K tokens is within the models' native 32K); with it matched, the overlap is \prelim{86\%} and \prelim{88\%} and the mean correlation \prelim{0.86}.
Key-token NLL on the test books, reimplementation / matched version: \mbox{Qwen3-0.6B} at 5, 10, 15 and 25\%: \prelim{2.945} / \prelim{2.655}, \prelim{1.602} / \prelim{1.667}, \prelim{1.295} / \prelim{1.315} and \prelim{1.059} / \prelim{0.997}; \mbox{Qwen3-8B} at 15\% and 25\%: \prelim{0.898} / \prelim{0.960} (difference \prelim{$-0.062$} [\prelim{$-0.113$}, \prelim{$-0.012$}]) and \prelim{0.789} / \prelim{0.771}; with \method{} at 15\% on \mbox{Qwen3-0.6B}: \prelim{0.811} / \prelim{0.836}.

\paragraph{ResKV.}
On top of SnapKV or CAKE, each head's budget is split between kept tokens and centroids of the discarded keys (k-means, 4 iterations).
Each centroid stores a mean key, a mean value and a count, and shares the softmax with the kept tokens through the paper's gated logit ($\tau=0.25$, $\alpha=12$).
The share of centroids per head (0--20\% of its budget) is chosen by the paper's validation proxy, using the 32 prompt positions just before the observation window.

\paragraph{Training-free compensations.}
The mean token is one compensation token over the discarded tokens (mean key, mean value, logit bias $\log n$), as in RazorAttention.
The MomentKV-style variant also stores $M=\frac1n\sum_j k_j v_j^\top$ and corrects the mean value by a first-order expansion of the softmax around the mean score, $\hat o_\Eset=\bar v+\frac{1}{\sqrt d}\,(M-\bar k\,\bar v^\top)^\top q$, merged with the kept tokens by the first-order share.
It is a moment summary in the spirit of MomentKV~\citep{momentkv}, not a full reimplementation of that method.

\paragraph{LESS.}
For the layer-local versus joint comparison we reimplement LESS~\citep{less} with its published kernels (rank 8, hidden size 512) on post-RoPE queries and keys, one query kernel per query head and one key kernel per KV head; its state costs 4 token-equivalents per head.
The layer-local arm is fitted as published (squared error to each layer's attention output, Adam, 40 epochs); the joint arm uses our KL objective with the training schedule of the eighth registration (the same steps and learning-rate schedule as the layer-local arm), after its first run did not train.
Results are in \cref{app:record}, test 29.

Learned eviction policies (DuoAttention, Flux Attention) and layer-level recurrent memories (AHN, Turnout) are discussed in \cref{sec:related,app:related} but not compared.

\section{Speed and memory}
\label{app:speed}

We decode with a real compressed cache on \mbox{Qwen3-8B} in bf16 on one RTX PRO 6000 GPU, as registered before the measurement (OSF registration 5, Section 5).
A batch is $B$ different validation books of the same length; each prompt is prefilled exactly and compressed on its own, its full cache is released right after compression, and the $B$ sequences then decode together.
CAKE keeps different numbers of tokens per head and sequence, so its batched cache is padded to the largest count per head (12--22\% padding at $B\ge8$, counted in the cache column of our files).
\method{}'s readout is compiled with \texttt{torch.compile} and CUDA graphs and skips heads that discard nothing, such as RazorAttention's protected heads; we wrote no custom kernel.
Before any timing, every changed decoding path matched the simulated evaluation in fp32 on this GPU ($|\Delta\mathrm{NLL}|\le8\times10^{-6}$).
\Cref{tab:speed} reports the median time per decoding step over 128 steps (after 8 warm-up steps), as the median of three separate runs, which agreed to within \prelim{0.6}\,ms; \cref{tab:speedmem} reports peak memory above the weights.
For comparison, both include the equal-parameter LoRA adapter of \cref{sec:exp-mech}, applied only while decoding.

\method{}'s cost per step falls with the batch size: it adds \prelim{2.6}--\prelim{3.2}\,ms to RazorAttention and \prelim{7.0}--\prelim{8.0}\,ms to CAKE at $B=1$ (\prelim{7}--\prelim{9\%} and \prelim{27}--\prelim{32\%} of a step), and \prelim{1.5}--\prelim{1.7}\,ms and \prelim{3.9}\,ms at $B=32$, under \prelim{1\%} and at most \prelim{3.1\%} of a step; the unmerged adapter costs about the same.
At $B=1$ and 16K tokens, RazorAttention + \method{} is about as fast as full attention (\prelim{39.3} vs.\ \prelim{41.4}\,ms); at 32K it is \prelim{1.7}$\times$ faster.
The larger gain is in throughput: full attention runs out of memory at $B=32$, so its best is at $B=8$ (\prelim{38} and \prelim{20} tokens/s at 16K and 32K), while RazorAttention + \method{} at $B=32$ generates \prelim{145} and \prelim{75} tokens/s, and CAKE + \method{} \prelim{251} and \prelim{137}.
\method{}'s arithmetic is small: at most \prelim{142} million multiply--adds per token (\prelim{1.9\%} of the model's \prelim{7.6} billion), and a fifth less under RazorAttention, whose protected heads it skips.
At 32K tokens, attention over the full cache alone costs \prelim{9.7} billion multiply--adds per token, and keeping a quarter of it saves about 50 times what \method{} adds; the remaining time at $B=1$ goes to many small operations per layer.
Merging the adapter into the weights removes its decoding cost, but the prefill still needs the original weights, so the merged copy adds \prelim{2.8}\,GiB.
With the full prompt cache released after compression, peak memory falls with the cache (\cref{tab:speedmem}); CAKE's allocation pass (an extra pass over the prompt in our implementation, \cref{app:baselines}) adds about \prelim{1.0} / \prelim{2.5}\,s of prefill at 16K / 32K tokens.
An earlier single-run measurement at $B=1$ on the same GPU model at another provider, with an engine that kept the full prompt cache until the first decoding step, gave the same picture with somewhat larger overheads (\method{} \prelim{4}--\prelim{10}\,ms) and full attention \prelim{3.8}\,ms faster at 16K; an earlier unfused implementation added 10--17\,ms.

\emph{KVzip (registration 9, Section 8).} With the same engine, protocol and GPU model, the version of KVzip matched to the official code at 10\% and 16K tokens takes \prelim{77.4}\,ms per step at $B=1$ and \prelim{122.6}\,ms at $B=32$; \method{} adds \prelim{8.8}\,ms (\prelim{11.4\%}) and \prelim{4.4}\,ms (\prelim{3.6\%}), and \prelim{0.3} and \prelim{9.5}\,MB to the cache.
These figures are for statistics stored in fp32, as in all our runs: on the models run in bf16 they take two token-equivalents per KV head while the budgets charge one, at most \prelim{0.25\%} of the cache (\mbox{Qwen3-8B} at 5\% of 8K tokens).
Prefill, including KVzip's scoring, takes \prelim{12.4}\,s per prompt with or without \method{}.
The three runs agreed to within \prelim{1.0}\,ms, and both decoding paths matched the simulated evaluation in fp32 ($|\Delta\mathrm{NLL}|\le6\times10^{-7}$).
Only \method{}'s overhead is meaningful here, not KVzip's absolute times: our engine loops over groups of heads with the same kept length, one or two per layer for CAKE and RazorAttention but up to eight under KVzip's per-head budgets, so at $B=1$ its step is dominated by many small operations.

\begin{table}[h]
\centering
\small
\caption{\mbox{Qwen3-8B}: decoding time per step (ms; median of three runs) with $B$ sequences decoded together; throughput is $B$ divided by the step time. OOM: out of memory. The adapter is the equal-parameter LoRA control (rank 41), applied only while decoding.}
\label{tab:speed}
\begin{tabular}{@{}lcccccc@{}}
\toprule
& \multicolumn{3}{c}{16K tokens} & \multicolumn{3}{c}{32K tokens} \\
\cmidrule(lr){2-4}\cmidrule(lr){5-7}
Method & $B=1$ & $B=8$ & $B=32$ & $B=1$ & $B=8$ & $B=32$ \\
\midrule
Full attention & \prelim{41.4} & \prelim{212.0} & OOM & \prelim{67.8} & \prelim{409.8} & OOM \\
\midrule
RazorAttention (25\%) & \prelim{36.6} & \prelim{71.7} & \prelim{219.7} & \prelim{37.6} & \prelim{122.1} & \prelim{422.9} \\
\quad + \method{} & \prelim{39.3} & \prelim{73.4} & \prelim{221.4} & \prelim{40.8} & \prelim{123.7} & \prelim{424.5} \\
\quad + adapter & \prelim{38.3} & \prelim{73.9} & \prelim{221.6} & \prelim{40.2} & \prelim{124.2} & \prelim{424.7} \\
\quad + adapter, merged & \prelim{31.9} & \prelim{69.9} & \prelim{217.7} & \prelim{35.2} & \prelim{120.3} & \prelim{421.2} \\
\midrule
CAKE (10\%) & \prelim{25.2} & \prelim{43.1} & \prelim{123.8} & \prelim{26.0} & \prelim{68.6} & \prelim{229.9} \\
\quad + \method{} & \prelim{33.2} & \prelim{46.6} & \prelim{127.7} & \prelim{33.0} & \prelim{72.1} & \prelim{233.8} \\
\bottomrule
\end{tabular}
\end{table}

\begin{table}[h]
\centering
\small
\caption{\mbox{Qwen3-8B}: peak memory above the weights (GiB) during prefill, compression and decoding.}
\label{tab:speedmem}
\begin{tabular}{@{}lcccc@{}}
\toprule
& \multicolumn{2}{c}{16K tokens} & \multicolumn{2}{c}{32K tokens} \\
\cmidrule(lr){2-3}\cmidrule(lr){4-5}
Method & $B=1$ & $B=32$ & $B=1$ & $B=32$ \\
\midrule
Full attention & \prelim{3.6} & OOM & \prelim{7.5} & OOM \\
\midrule
RazorAttention (25\%) & \prelim{2.1} & \prelim{24.7} & \prelim{4.3} & \prelim{50.3} \\
\quad + \method{} & \prelim{2.1} & \prelim{24.7} & \prelim{4.3} & \prelim{50.3} \\
\quad + adapter, merged & \prelim{4.9} & \prelim{27.5} & \prelim{7.1} & \prelim{53.1} \\
\midrule
CAKE (10\%) & \prelim{1.7} & \prelim{11.6} & \prelim{3.6} & \prelim{24.2} \\
\quad + \method{} & \prelim{1.7} & \prelim{11.6} & \prelim{3.6} & \prelim{24.2} \\
\bottomrule
\end{tabular}
\end{table}

\section{Memory accounting}
\label{app:memory}

\paragraph{Per request.}
\mbox{Qwen3-0.6B} and \mbox{Qwen3-8B} both have 8 KV heads of dimension 128 per layer, so one token's keys and values take 4\,KiB per layer in bf16.
A compressed KV head stores its kept tokens plus, for \method{}, the count, mean key and mean value of its discarded tokens: about one token-equivalent.
The recurrent-state variant stores a bf16 $128\times128$ state as well, 64 token-equivalents, or 65 with the statistics.
Budgets in the paper include these costs.

\paragraph{Fixed weights.}
The networks $f$ and $g$ have 1,024,856 (\mbox{Qwen3-0.6B}) and 1,092,456 (\mbox{Qwen3-8B}) parameters per layer (2.0--2.2\,MB in bf16), shared by all requests; $g$ accounts for 957,256 of them.
For one 7,168-token prompt, a layer's full cache is 28\,MiB; at 15\% of it, the cache shrinks to 4.2\,MiB, saving 23.8\,MiB.
At batch size 1, the weights are therefore about 9\% of the memory saved, or about half the size of the compressed cache itself.
The share falls with the number of requests served together and with context length: at 128K tokens, one layer's full cache is 512\,MiB, and the weights are below 0.5\% of the savings.
A contribution network of width 32 instead of 233 (\prelim{199{,}952} instead of \prelim{1{,}024{,}856} parameters per layer on \mbox{Qwen3-0.6B}) keeps \prelim{88\%} of \method{}'s gain (CI [\prelim{84}, \prelim{92}]; RazorAttention at 15\%, validation, registration 2), so most of the benefit survives at a fifth of the size.